\documentclass[conference]{IEEEtran}
\usepackage{times}

\usepackage[numbers,sort]{natbib}
\usepackage[bookmarks=true,hidelinks]{hyperref}
\usepackage{amsmath,amssymb}
\usepackage{graphicx}
\usepackage{booktabs,tabularx}
\usepackage{array,colortbl}
\newcolumntype{M}[1]{>{\centering\arraybackslash}p{#1}}
\usepackage{capt-of}
\usepackage{tikz}
\usetikzlibrary{arrows.meta}
\definecolor{ehiInk}{HTML}{283E56}
\definecolor{ehiBlue}{HTML}{41668C}
\definecolor{ehiSage}{HTML}{416E73}
\definecolor{ehiClay}{HTML}{8A6556}
\definecolor{ehiLavender}{HTML}{6C6884}
\definecolor{ehiRule}{HTML}{C8D5E0}
\definecolor{ehiMist}{HTML}{F0F4F8}
\definecolor{qualBlue}{HTML}{41668C}
\definecolor{qualGreen}{HTML}{416E73}
\definecolor{qualClay}{HTML}{8A6556}
\definecolor{qualRule}{HTML}{C8D5E0}
\definecolor{qualMuted}{HTML}{4F6273}
\definecolor{qualFailure}{HTML}{9A5867}
\definecolor{qualContact}{HTML}{149967}
\definecolor{qualUnknown}{HTML}{ACB6BD}
\definecolor{qualLow}{HTML}{E6EDEA}
\definecolor{qualMid}{HTML}{F6AF69}
\definecolor{qualHigh}{HTML}{B13E1A}

\definecolor{touchBlue}{HTML}{003B87}
\newcommand{\touchprint}{%
  \begin{tikzpicture}[x=.82bp,y=-.82bp,baseline=-14.8bp,
      line width=1.05bp,line cap=round,line join=round,draw=touchBlue]
    \draw (4,3.2) .. controls (7.6,.3) and (13.2,.2) .. (16.8,3.4);
    \draw (1.4,10.6) .. controls (1.5,6.2) and (5.7,3.5) .. (10.1,3.5)
      .. controls (15.5,3.5) and (19.2,7.2) .. (18.7,12.5);
    \draw (1.5,13) -- (1.2,14.4);
    \draw (2.9,17.1) .. controls (4.9,13.8) and (2.5,9.3) .. (7.0,6.8);
    \draw (9.3,6.1) .. controls (13.3,5.6) and (16.7,8.6) .. (16.2,12.6)
      .. controls (16,14.2) and (16.1,16.1) .. (16.8,17.5);
    \draw (4.9,19.1) .. controls (7.7,14.7) and (5,8.5) .. (10.2,8.5)
      .. controls (12.4,8.5) and (14,10.1) .. (13.7,12.8);
    \draw (13.5,15.1) .. controls (13.6,17.2) and (13.8,18.6) .. (14.5,19.8);
    \draw (10.1,11.1) .. controls (8.9,11.1) and (9.9,16.6) .. (7.3,20.4);
    \draw (11.2,15.2) .. controls (11.1,17.1) and (10.9,19.2) .. (10.1,21);
  \end{tikzpicture}%
}

\newcommand{\papertitle}{Touch-AoE: Joint Tactile and Geometric Modeling\texorpdfstring{\\}{ }of Egocentric Hand Manipulation}
\hypersetup{pdftitle={\papertitle},pdfauthor={Yifan Yang, Yanlin Jin, Bowen Yang, Yunliang Wang, Zishuo Li, Zhaowen Zhou, Changtao Miao, Zhao Zhang, Qun Zhang, Yingtian Xu, Bo Zhang, Zhe Li, Kai Zhu},pdfsubject={Preprint}}

\begin{document}
\pagestyle{plain}
\onecolumn
\thispagestyle{empty}
\enlargethispage{36bp}
\begingroup
\fontfamily{lmr}\selectfont
\setlength{\parindent}{0pt}
\vspace*{-31bp}
\noindent\includegraphics[height=18bp]{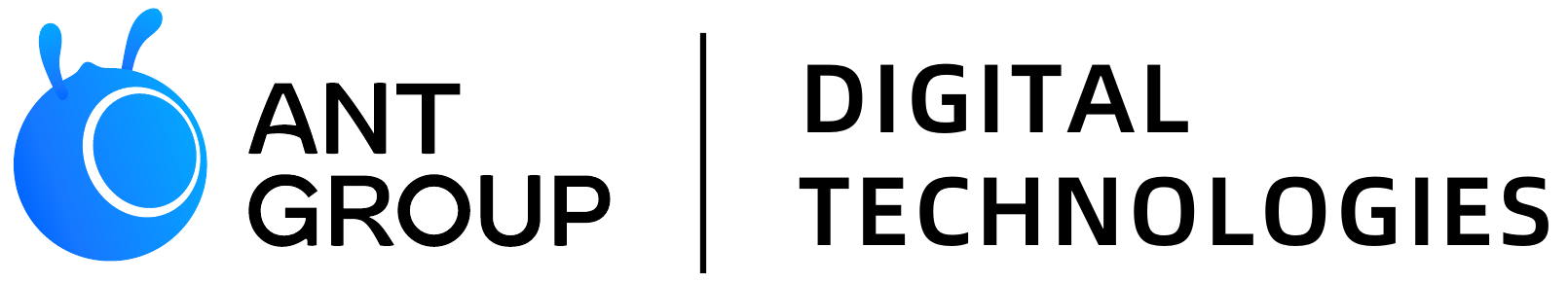}%
\hfill{\color{qualMuted}\fontsize{8.5}{10}\selectfont{December 22, 2026}}\par
\vspace{3bp}
{\color{qualMuted}\hrule height .5bp}
\vspace{17bp}

\begingroup
\raggedright
{\color{touchBlue}\fontsize{18.25}{22}\fontseries{bx}\selectfont
  \touchprint\hspace{4bp}\papertitle\par}
\vspace{12.145bp}
{\fontsize{11}{13}\selectfont\bfseries
  Yifan Yang\textsuperscript{1,2,*},
  Yanlin Jin\textsuperscript{1,*},
  Bowen Yang\textsuperscript{1,*,\ensuremath{\dagger}},
  Yunliang Wang\textsuperscript{1},
  Zishuo Li\textsuperscript{1},
  Zhaowen Zhou\textsuperscript{1},\\[1pt]
  Changtao Miao\textsuperscript{1},
  Zhao Zhang\textsuperscript{3},
  Qun Zhang\textsuperscript{3},
  Yingtian Xu\textsuperscript{4},
  Bo Zhang\textsuperscript{1},
  Zhe Li\textsuperscript{1},
  Kai Zhu\textsuperscript{1,\ensuremath{\dagger}}\par}
\vspace{3bp}
{\fontsize{9.5}{11.5}\selectfont
  \textsuperscript{1}Ant Digital Technologies, Ant Group\quad
  \textsuperscript{2}Institute of Automation, Chinese Academy of Sciences\\
  \textsuperscript{3}CHINGMU Vision Technology\quad
  \textsuperscript{4}Tachin Technology\\[1pt]
  \textsuperscript{*}Equal contribution\quad
  \textsuperscript{\ensuremath{\dagger}}Corresponding authors\par}
\vspace{2bp}
{\fontsize{9.5}{11.5}\selectfont
  \href{https://ant-research.github.io/Touch-AoE/}{\textcolor{touchBlue}{\textbf{Project Page}}}\enspace\textbar\enspace
  \href{https://github.com/ant-research/Touch-AoE}{\textcolor{touchBlue}{\textbf{GitHub}}}\enspace\textbar\enspace
  \href{https://www.modelscope.cn/datasets/inclusionAI/Touch-AoE}{\textcolor{touchBlue}{\textbf{ModelScope}}}\enspace\textbar\enspace
  \href{https://huggingface.co/datasets/inclusionAI/Touch-AoE}{\textcolor{touchBlue}{\textbf{Hugging Face}}}\par}
\endgroup

\vspace{10bp}
{\fontsize{10}{13.1}\selectfont
  \textbf{Abstract:}\enspace Human egocentric video captures dexterous manipulation at scale. Robots learning from it need supervision for hand–object approach, contact onset, and changes in tactile response during contact. Touch-AoE unifies this supervision using measured geometry and touch. We define the \textbf{Ego Hand Interface (EHI)} to represent hand pose, a surface interaction field (SIF), contact, and relative tactile response on a shared hand mesh. We introduce \textbf{FeelFormer}, a model that jointly predicts these fields for both hands from four consecutive RGB frames and camera intrinsics. We train it using hand poses, object motion capture, and tactile glove measurements synchronized with egocentric video. Our public evaluation spans 14 datasets. Bidirectional appearance pairing and regional contrastive learning reduce aligned joint error by 2.0\,mm on real gloved video and raise response cIoU by 9.0 percentage points on edited bare-hand video. FeelFormer improves response vIoU over tactile specialists. Two high-precision systems provide geometry and touch for \textbf{Touch-AoE GT}. Qualitative examples on in-the-wild egocentric video show FeelFormer generalizing to novel objects in unseen scenes. We validate the transferability and scaling effects of FeelFormer Annotations for tactile forecasting on a physical dexterous hand. We publicly release FeelFormer, Touch-AoE GT, and FeelFormer Annotations.
\par}
\vspace{11bp}
\normalfont
\noindent\begin{minipage}{\textwidth}
  \centering
  \includegraphics[scale=0.25]{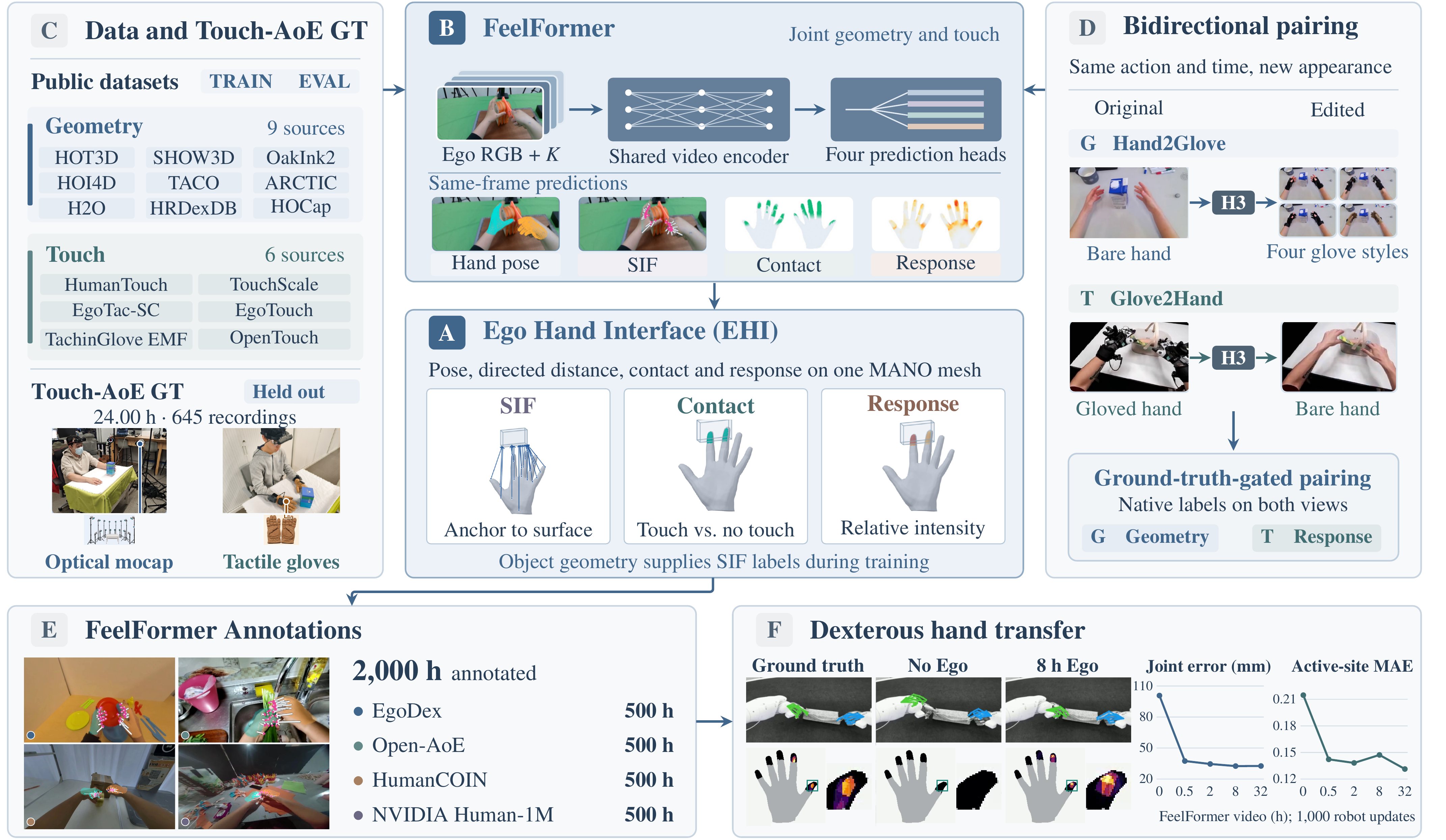}\par
  \nointerlineskip
  \makeatletter
  \long\def\@makecaption#1#2{%
    \vskip 5bp
    \fontfamily{lmr}\fontsize{9}{10.8}\selectfont
    \textbf{Figure~\thefigure}\enspace\textbar\enspace #2\par}
  \makeatother
  \captionof{figure}{Overview of Touch-AoE. (A) We define the task of predicting the \textbf{Ego Hand Interface (EHI)}. (B) \textbf{FeelFormer} estimates four fields from RGB and camera intrinsics. (C) Public data support training and testing. Two systems collect geometric and tactile ground truth for \textbf{Touch-AoE GT}, our independent evaluation set. (D) Bidirectional pairing shares labels across bare and gloved views. (E) FeelFormer Annotations cover 2,000 hours of egocentric video, approximately 500 hours per source. (F) We test whether these annotations make human video useful for dexterous robot learning. Ego pretraining improves both hand pose and tactile response prediction on a real dexterous hand.}
  \label{fig:overview}
\end{minipage}\par

\endgroup
\twocolumn

\begingroup
\linespread{1.025}\selectfont
\section{Introduction}

\begin{figure}[!t]
  \centering
  \includegraphics[scale=0.25]{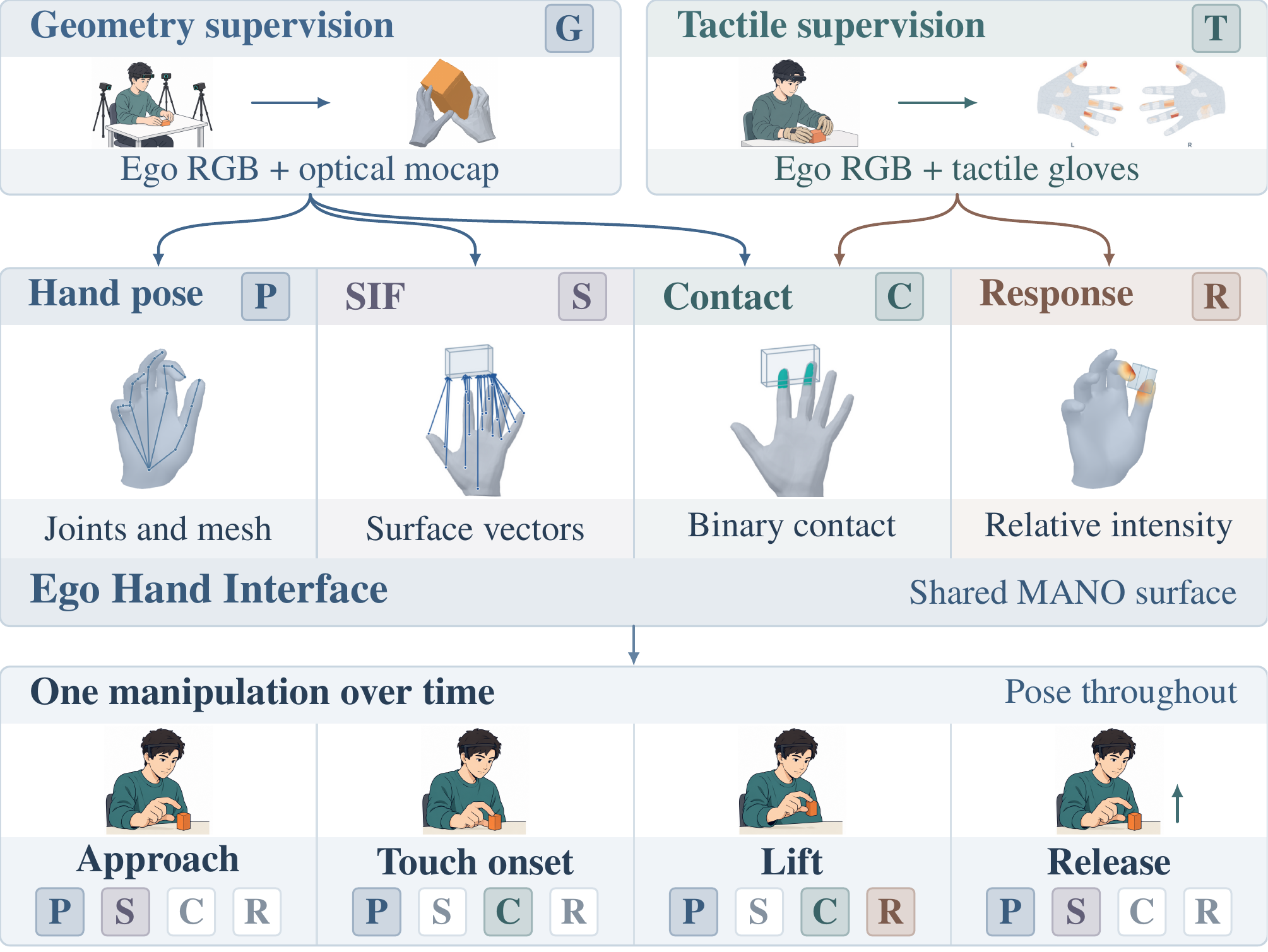}\space\space
  \caption{Ego Hand Interface. Geometry (G) and tactile (T) supervision map to four fields on the same MANO surface. Matching badges mark pose throughout, the Surface Interaction Field (SIF) before touch and after release, contact during the grasp, and relative response under load.}
  \label{fig:ehi}
\end{figure}

Dexterous manipulation requires coordinating hand motion with the forces exerted on objects. When lifting a cup of water, for example, the fingers approach its surface, establish contact, and progressively support its weight. Substantial changes in contact force can occur with minimal changes in hand pose, while tactile signals alone reveal little about the approach before contact. Learning dexterous manipulation from large-scale egocentric video~\citep{egomimic2025,egoscale2026} therefore calls for joint modeling of geometry and touch throughout the interaction~\citep{being2026,trex2026}. Existing hand–object geometry datasets~\citep{arctic2023,h2o2021,hoi4d2022,hot3d2025,show3d2026} capture approach and contact but leave subsequent load changes unmeasured, while tactile-glove datasets~\citep{touchanything2026,egotac2026,touchsight2026,touchscale2026,opentouch2025} measure these changes but often lack precise 3D annotations.

Humans can grasp unfamiliar objects even when parts of their surfaces are hidden from view~\citep{klein2020grasp}. The hand provides a natural and reusable reference for interaction across diverse objects and tasks~\citep{contactforge2026,tactohand2026}. Its consistent surface topology allows us to relate the local geometry before contact to the tactile response that follows, without explicitly reconstructing every object. Motivated by this perspective, we introduce Touch-AoE (Fig.~\ref{fig:overview}) and its Ego Hand Interface (EHI), which represents hand pose, a directed Surface Interaction Field (SIF), contact, and relative tactile response on a shared hand mesh. FeelFormer jointly learns these four fields from complementary supervision and predicts them from egocentric RGB video and camera intrinsics.

Geometry recordings typically show bare hands, and tactile gloves change hand appearance. We introduce bidirectional appearance pairing, which edits the same manipulation so gloved views inherit geometry labels and bare-hand views inherit tactile labels. Regional contrast aligns the paired features.

At a fixed training budget, edits lower PA-MPJPE on gloved HumanTouch~\citep{humantouch2026} video from 20.93 to 17.50\,mm and raise response cIoU on bare-hand Glove2Hand~\citep{glove2hand2026} edits from 16.16\% to 22.82\%. FeelFormer-Full reaches 18.91\,mm and 25.20\%, respectively (Table~\ref{tab:ablation}). Touch-AoE GT provides geometric (G) and tactile (T) data as ground truth for independent evaluation. In-the-wild examples show FeelFormer generalizing to novel objects in unseen scenes.

Pretraining on FeelFormer Annotations improves tactile forecasting on a physical dexterous hand. At fixed fine-tuning data and budget, gains grow with more in-the-wild video. Our contributions connect measured interaction to robot learning:

\begin{itemize}
  \item \textbf{Formulating the full contact process.} EHI represents the hand’s approach, contact onset, and sustained tactile response with four fields on a shared hand mesh.
  \item \textbf{Learning from complementary data sources.} Generative pairing transfers geometry and tactile labels between bare and gloved views of the same manipulation, bridging incomplete ground truth in individual recordings.
  \item \textbf{Extending the value of egocentric video for robot learning.} We turn ordinary video into geometry and touch supervision, yielding transfer and scaling gains in tactile forecasting on a physical dexterous hand.
\end{itemize}

\section{Related Work}

\textbf{Geometry at the hand--object interface.}
Egocentric 3D tracking provides hand and object poses \citep{h2o2021,hoi4d2022,hot3d2025,oakink22024}. Contact and distance describe grasp geometry, while nearest-surface vectors also encode the direction of separation \citep{arctic2023,contactopt2021,show3d2026,golf2026}. TactoHand derives force labels from object motion and gravity using a shared 1\,kg reference mass, which leaves the force scale dependent on that assumption \citep{tactohand2026}. EHI relates directed geometry to relative tactile response learned from glove measurements on the same hand surface.

\textbf{Learning tactile signals from video.}
Glove recordings distinguish contact location from load intensity \citep{egopressure2025,touchanything2026,touchscale2026,opentouch2025}, and joint models link these signals to pose or geometric contact \citep{egotac2026,rlhnd2026}. Wearable sensors also change hand appearance. Glove removal transfers measured tactile labels to edited bare-hand video \citep{glove2hand2026,touchsight2026}. Editing in both directions also gives gloved views geometric supervision from the original bare-hand recordings. Shared contact states allow us to align regional features across appearances.

\textbf{From human video to dexterous robots.}
Human video supplies visual and motion priors for dexterity \citep{videodex2023,egomimic2025,egoscale2026}. Contact-aware pretraining and tactile-reactive control extend these priors to physical interaction \citep{being2026,ttp2026,trex2026}. The gap to the object describes approach, while tactile response tracks load changes once contact begins. FeelFormer Annotations carry both signals into video pretraining for robot hand pose and tactile forecasting. Held-out robot demonstrations provide measured pose and tactile references for assessing this transfer.

\section{Ego Hand Interface}
\label{sec:interface}

\begin{figure*}[t]
  \centering
  \includegraphics[scale=0.25]{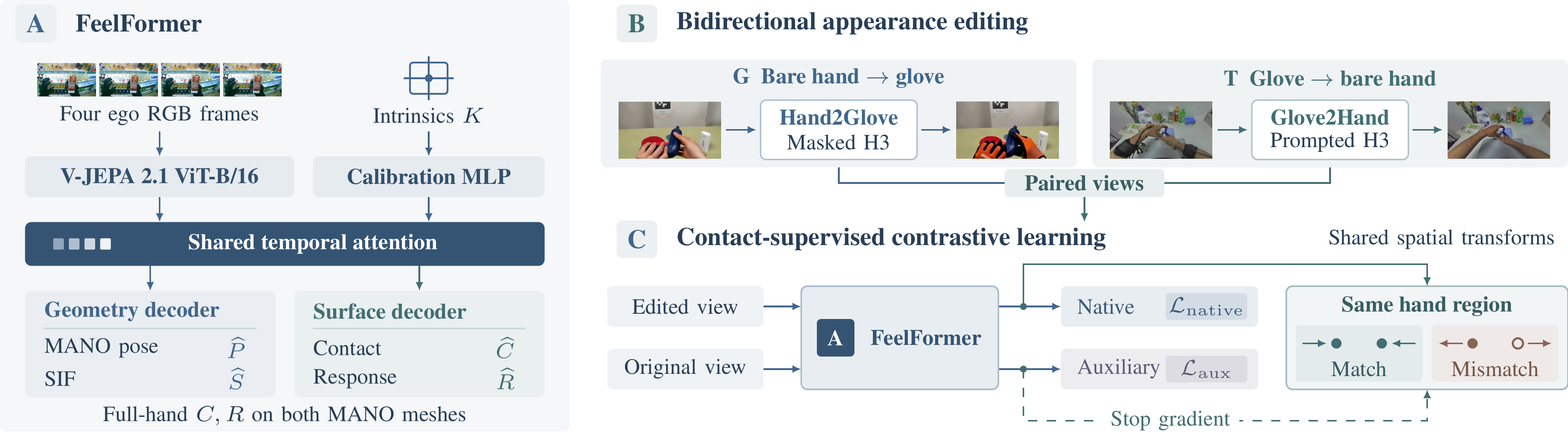}\space\space
  \caption{FeelFormer and paired learning. (A) FeelFormer uses four RGB frames and camera intrinsics to estimate pose, SIF, contact, and response for both hands. (B) MiniMax H3~\citep{minimaxh32026} adds or removes gloves while retaining source frame indices and labels. (C) We augment the paired views and compare features within each hand region, pulling them together when contact states match and pushing them apart when the states differ.}
  \label{fig:pairing}
\end{figure*}

FeelFormer predicts both hands at time \(t\) from four causal RGB frames \(X_t=I_{t-3:t}\) (Fig.~\ref{fig:ehi}). For each hand, \(\mathcal E=(P,S,C,R)\). The pose \(P=(J,V)\) comprises 21 joints and 778 MANO vertices in metric camera coordinates \citep{mano2017}. For each surface anchor \(i\), fixed vertex indices \(f_{ik}\) and barycentric weights \(\lambda_{ik}\) define the anchor and its Surface Interaction Field (SIF) target
\begin{equation}
\begin{aligned}
 a_i &= \textstyle\sum_{k=1}^{3}\lambda_{ik}v_{f_{ik}}, \\
 q_i^\star &= \arg\min_{q\in\mathcal O}\|q-a_i\|_2,\quad
 S_i=q_i^\star-a_i.
\end{aligned}
 \label{eq:sif}
\end{equation}
The magnitude of \(S_i\) measures the local gap before contact. Its direction points to the closest surface. Object geometry supplies endpoint targets for the video-based predictor.

Contact \(C_j\) is binary. For sources with geometric contact, a native threshold \(\tau_s\) gives \(C_j=\mathbf1[d(v_j,\mathcal O)<\tau_s]\). Tactile sources supply their native sensor contact definition. Relative response \(R\in[0,1]^{778}\) is learned through an observation model tied to each source \(s\)'s sensor footprint,
\begin{equation}
 z_s=N_s(r_s^{\mathrm{raw}}),\qquad \widehat z_s=O_s(\widehat R).
 \label{eq:observation}
\end{equation}
Here \(N_s\) normalizes a device's measurements and \(O_s\) reads the sensor footprint on the predicted surface. Each field has a validity mask. Observed zero is a valid response target.

\linespread{1.03}\selectfont
\section{Learning from Geometry and Touch}
\label{sec:method}

\subsection{Data and Touch-AoE GT}

Training uses eight geometry and five tactile sources (Appendix~\ref{app:data}). Each source supervises its observed fields and regions (Eq.~\eqref{eq:observation}). The 14 public datasets span 293 equivalent hours at 30~Hz. We split 12 by recording group for in-domain evaluation and hold out OakInk2 and OpenTouch for cross-source tests.

Public test videos may overlap a method's training data. For a fair comparison, we collected Touch-AoE GT independently (Fig.~\ref{fig:data-benchmark}). We exclude its recordings and derived views from training and model selection. We score methods on the same frames and observed regions per task.

Our setup cannot measure bare-hand geometry and touch precisely in the same grasp. A glove changes the contact surface, while a tighter grip can increase fingertip load with little change in hand pose. We therefore use two capture systems. Optical motion capture and object scans yield pose, SIF, and geometric contact (11.81~h). Gloves measure contact and relative response (12.19~h). Together the tracks span 24~h and 645 recordings (Appendix~\ref{app:capture}).

\begin{figure*}[!t]
  \centering
  \includegraphics[scale=0.25]{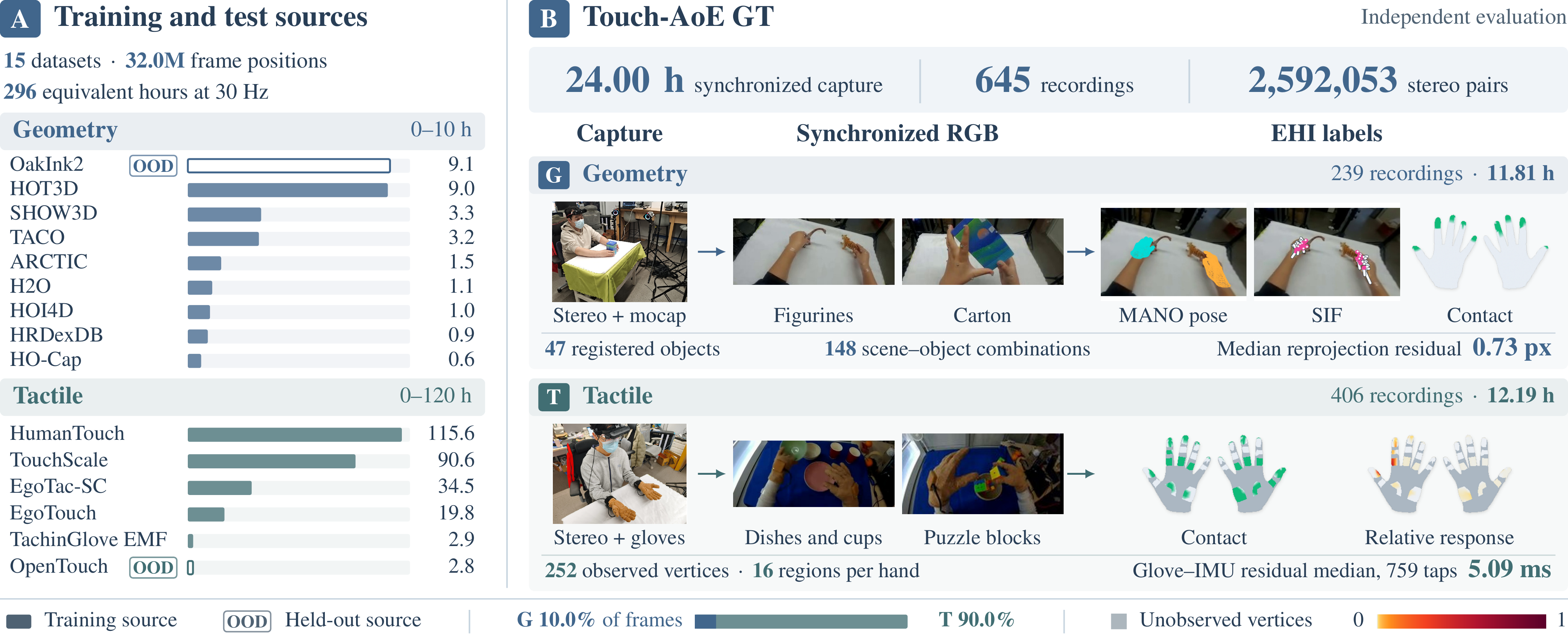}
  \caption{Training, public tests, and Touch-AoE GT. (A) Frame-equivalent hours of training and public test sources on separate scales by track. (B) Synchronized capture yields geometry and tactile references for independent evaluation. Residuals summarize calibration and synchronization checks.}
  \label{fig:data-benchmark}
\end{figure*}

\subsection{FeelFormer}

FeelFormer (Fig.~\ref{fig:pairing}A) fine-tunes V-JEPA 2.1 ViT-B/16 \citep{murlabadia2026vjepa21} on four \(512\times288\) RGB frames from one egocentric camera. It predicts \(\widehat{\mathcal E}_t=f_\theta(X_t,K,m_K)\), where \(m_K\) masks missing calibration. Geometry queries back-project patch centers \(\widetilde u\) to camera rays. A crop or resize \(A\) preserves the ray,
\begin{equation}
 r=K^{-1}\widetilde u=(AK)^{-1}(A\widetilde u).
 \label{eq:ray}
\end{equation}
Augmentations that move camera-space targets transform the labels with the image and camera.

Geometry queries regress MANO pose, shape, translation and surface endpoints. Subtracting anchors on the predicted mesh gives \(\widehat S\) in Eq.~\eqref{eq:sif}. A second decoder reads local hand features and predicts a shared vertex contact field and a separate relative response field.

G and T alternate optimizer updates of up to 128 primary windows. For valid elements \(\Omega_{d,k}\) of target \(k\) in domain \(d\), define the masked mean \(\langle a\rangle_{\Omega}=\sum_{i\in\Omega}a_i/\max(1,|\Omega|)\). The native loss sums these means across the valid fields,
\begin{equation}
 \mathcal L_{\mathrm{native}}^{d}
 =\sum_{k\in\mathcal K_d}\lambda_k
   \big\langle \ell_{d,k}(\widehat y_k,y_k)\big\rangle_{\Omega_{d,k}} .
 \label{eq:native}
\end{equation}
\(\mathcal K_G\) includes vertices, joints, anchors, endpoints, SIF and contact. \(\mathcal K_T\) contains contact and measured response. Training uses all valid frames in a window, and evaluation scores only the final frame of each window.

\begin{table*}[t]
\centering\footnotesize
\setlength{\abovecaptionskip}{2pt}
\setlength{\tabcolsep}{2pt}
\renewcommand{\arraystretch}{1.00}
\caption{Hand pose, interaction geometry, and touch on ID, OOD, and Touch-AoE GT (AoE). \textbf{Bold} marks first and \underline{underlining} second.}
\label{tab:specialists}
\begingroup\setlength{\tabcolsep}{1.4pt}
\begin{tabularx}{\linewidth}{@{}p{61pt}*{9}{>{\centering\arraybackslash}X}@{\hspace{6pt}}*{9}{>{\centering\arraybackslash}X}@{}}
\toprule
\multicolumn{19}{@{}l}{\textbf{A. 3D geometry} (OakInk2 OOD)}\\[1pt]
 & \multicolumn{9}{c}{\textbf{Hand pose}} & \multicolumn{9}{c}{\textbf{Surface interaction field (SIF)}}\\
\cmidrule(lr){2-10} \cmidrule(lr){11-19}
 & \multicolumn{3}{c}{MPJPE (mm) $\downarrow$} & \multicolumn{3}{c}{PA-MPJPE (mm) $\downarrow$} & \multicolumn{3}{c}{MPVPE (mm) $\downarrow$} & \multicolumn{3}{c}{EPE (mm) $\downarrow$} & \multicolumn{3}{c}{Acc@10 (\%) $\uparrow$} & \multicolumn{3}{c}{Acc@50 (\%) $\uparrow$}\\
\cmidrule(lr){2-4} \cmidrule(lr){5-7} \cmidrule(lr){8-10} \cmidrule(lr){11-13} \cmidrule(lr){14-16} \cmidrule(lr){17-19}
Method & ID & OOD & \textcolor{ehiBlue}{\textbf{AoE}} & ID & OOD & \textcolor{ehiBlue}{\textbf{AoE}} & ID & OOD & \textcolor{ehiBlue}{\textbf{AoE}} & ID & OOD & \textcolor{ehiBlue}{\textbf{AoE}} & ID & OOD & \textcolor{ehiBlue}{\textbf{AoE}} & ID & OOD & \textcolor{ehiBlue}{\textbf{AoE}}\\
\midrule
WiLoR & 58.04 & 65.10 & \textbf{54.07} & 7.12 & \textbf{6.87} & \textbf{9.79} & 58.17 & 64.70 & \textbf{54.47} & \textendash & \textendash & \textendash & \textendash & \textendash & \textendash & \textendash & \textendash & \textendash\\
HaWoR & 52.12 & 66.47 & \underline{72.94} & 7.93 & 7.59 & \underline{10.07} & 51.97 & 65.55 & \underline{72.43} & \textendash & \textendash & \textendash & \textendash & \textendash & \textendash & \textendash & \textendash & \textendash\\
SIF-R50 & \textendash & \textendash & \textendash & \textendash & \textendash & \textendash & \textendash & \textendash & \textendash & 26.36 & 61.79 & 39.79 & 32.67 & \underline{14.77} & \textbf{17.52} & 88.93 & 64.65 & 78.21\\
\addlinespace[1pt]
FeelFormer-Naive & \underline{31.07} & \textbf{56.32} & 106.34 & \underline{6.80} & 7.74 & 10.40 & \underline{30.94} & \textbf{55.91} & 105.77 & \underline{20.39} & \underline{51.67} & \textbf{31.73} & \underline{38.20} & 14.62 & 12.86 & \underline{93.38} & \underline{72.76} & \textbf{85.37}\\
\rowcolor{ehiSage!12}
FeelFormer-Full & \textbf{30.59} & \underline{59.41} & 94.16 & \textbf{6.79} & \underline{7.49} & 10.30 & \textbf{30.45} & \underline{59.17} & 93.76 & \textbf{19.23} & \textbf{50.67} & \underline{32.72} & \textbf{40.43} & \textbf{16.17} & \underline{14.00} & \textbf{94.04} & \textbf{74.98} & \underline{84.58}\\
\bottomrule\end{tabularx}
\endgroup\par\vspace{2pt}
\begin{tabularx}{\linewidth}{@{}p{61pt}*{5}{*{3}{>{\centering\arraybackslash}X}}@{}}
\multicolumn{16}{@{}l}{\textbf{B. Hand--object proximity} (OakInk2 OOD)}\\[1pt]
 & \multicolumn{3}{c}{ADE (mm) $\downarrow$} & \multicolumn{3}{c}{ADE-100 (mm) $\downarrow$} & \multicolumn{3}{c}{Acc@10 mm (\%) $\uparrow$} & \multicolumn{3}{c}{Acc@50 mm (\%) $\uparrow$} & \multicolumn{3}{c}{Accel. (m/s$^2$) $\downarrow$}\\
\cmidrule(lr){2-4} \cmidrule(lr){5-7} \cmidrule(lr){8-10} \cmidrule(lr){11-13} \cmidrule(lr){14-16}
Method & ID & OOD & \textcolor{ehiBlue}{\textbf{AoE}} & ID & OOD & \textcolor{ehiBlue}{\textbf{AoE}} & ID & OOD & \textcolor{ehiBlue}{\textbf{AoE}} & ID & OOD & \textcolor{ehiBlue}{\textbf{AoE}} & ID & OOD & \textcolor{ehiBlue}{\textbf{AoE}}\\
\midrule
SIF-R50 & 17.42 & 46.97 & 27.71 & 10.37 & 23.09 & 17.76 & 56.10 & 32.01 & 38.03 & 93.51 & 74.65 & 86.88 & 0.920 & 1.036 & 1.180\\
TactoHand\textsuperscript{a} & 16.95 & \textendash & 19.33 & 9.04 & \textendash & \textbf{11.36} & 58.18 & \textendash & \textbf{45.60} & 92.78 & \textendash & 92.24 & 1.038 & \textendash & 0.990\\
\addlinespace[1pt]
FeelFormer-Naive & \underline{11.57} & \underline{34.49} & \textbf{17.83} & \underline{7.55} & \underline{14.32} & 11.59 & \underline{67.09} & \underline{38.72} & \underline{42.20} & \underline{96.97} & \underline{83.43} & \textbf{94.79} & \underline{0.686} & \underline{0.636} & \textbf{0.849}\\
\rowcolor{ehiSage!12}
FeelFormer-Full & \textbf{10.88} & \textbf{34.45} & \underline{18.86} & \textbf{7.41} & \textbf{14.20} & \underline{11.51} & \textbf{68.43} & \textbf{41.06} & 41.95 & \textbf{97.25} & \textbf{83.96} & \underline{93.56} & \textbf{0.638} & \textbf{0.610} & \underline{0.948}\\
\bottomrule\end{tabularx}
\par\vspace{2pt}
\begingroup\setlength{\tabcolsep}{1.35pt}
\begin{tabularx}{\linewidth}{@{}p{74pt}*{6}{*{3}{>{\centering\arraybackslash}X}}@{}}
\multicolumn{19}{@{}l}{\textbf{C. Measured tactile contact and response} (OpenTouch OOD)}\\[1pt]
 & \multicolumn{3}{c}{AUROC (\%) $\uparrow$} & \multicolumn{3}{c}{AP (\%) $\uparrow$} & \multicolumn{3}{c}{AUPRC (\%) $\uparrow$} & \multicolumn{3}{c}{cIoU @ 0.001 (\%) $\uparrow$} & \multicolumn{3}{c}{Max cIoU (\%) $\uparrow$} & \multicolumn{3}{c}{Resp. vIoU (\%) $\uparrow$}\\
\cmidrule(lr){2-4} \cmidrule(lr){5-7} \cmidrule(lr){8-10} \cmidrule(lr){11-13} \cmidrule(lr){14-16} \cmidrule(lr){17-19}
Method & ID & OOD & \textcolor{ehiBlue}{\textbf{AoE}} & ID & OOD & \textcolor{ehiBlue}{\textbf{AoE}} & ID & OOD & \textcolor{ehiBlue}{\textbf{AoE}} & ID & OOD & \textcolor{ehiBlue}{\textbf{AoE}} & ID & OOD & \textcolor{ehiBlue}{\textbf{AoE}} & ID & OOD & \textcolor{ehiBlue}{\textbf{AoE}}\\
\midrule
EgoTac & 61.18 & 58.31 & 56.08 & 47.92 & 80.96 & 28.44 & 47.32 & 80.72 & 27.58 & 20.84 & 35.54 & 9.29 & 24.55 & 56.10 & 9.44 & 13.91 & 22.61 & 7.65\\
TouchAnything & 68.33 & 59.80 & \underline{61.64} & 51.98 & 79.61 & \textbf{31.07} & 53.08 & 79.34 & \underline{29.72} & 24.69 & 57.15 & 10.25 & \textbf{32.28} & \textbf{80.63} & \underline{12.95} & 15.27 & 20.86 & 6.50\\
TouchAnything v2\textsuperscript{b} & 60.79 & \textendash & \textbf{64.14} & 46.20 & \textendash & 30.86 & 45.00 & \textendash & 29.29 & \textbf{29.77} & \textendash & 11.65 & \underline{31.40} & \textendash & 11.76 & 11.72 & \textendash & 9.51\\
TouchAnnotator\textsuperscript{c} & 54.12 & 58.70 & 51.36 & 42.76 & 79.19 & 22.56 & 41.76 & 79.43 & 22.13 & 15.59 & 38.38 & 7.39 & 16.39 & 39.80 & 7.41 & 10.54 & 22.11 & 9.09\\
TactoHand\textsuperscript{d} & 54.09 & 59.80 & 55.87 & 40.52 & \underline{82.20} & 27.67 & 39.87 & \underline{82.00} & 26.86 & 25.72 & 68.67 & \textbf{12.47} & 31.11 & \underline{78.74} & 12.66 & 8.75 & 21.70 & 10.34\\
\addlinespace[1pt]
FeelFormer-Naive & \underline{85.60} & \textbf{63.08} & 57.08 & \underline{70.81} & 81.80 & \underline{30.93} & \underline{70.11} & 81.59 & \textbf{30.11} & 28.50 & \underline{68.95} & \underline{11.86} & \textbf{32.28} & \textbf{80.63} & \textbf{13.22} & \underline{22.01} & \underline{24.13} & \underline{11.17}\\
\rowcolor{ehiSage!12}
FeelFormer-Full & \textbf{87.13} & \underline{61.65} & 53.00 & \textbf{73.15} & \textbf{82.50} & 28.63 & \textbf{72.42} & \textbf{82.32} & 27.88 & \underline{29.42} & \textbf{73.19} & 11.43 & \textbf{32.28} & \textbf{80.63} & 12.40 & \textbf{23.58} & \textbf{25.89} & \textbf{12.57}\\
\bottomrule\end{tabularx}\endgroup
\par\smallskip
\begin{minipage}{\linewidth}\scriptsize\raggedright
\textsuperscript{a} Includes ARCTIC and OakInk2 in training. \textsuperscript{b} Trains on OpenTouch. \textsuperscript{c} Zero outside 127 mapped vertices per hand. \textsuperscript{d} Train-calibrated force.
\end{minipage}\par
\vspace{3pt}
\setlength{\tabcolsep}{1.35pt}
\centering
\caption{FeelFormer variants. Slashes separate ID/OOD. \textsuperscript{a} Regional cIoU at 0.1. \textbf{Bold} marks first and \underline{underlining} second.}
\label{tab:ablation}
\begin{tabular}{p{65pt}M{52pt}M{57pt}M{50pt}M{47pt}M{45pt}M{46pt}M{64pt}M{64pt}}
\toprule
& \multicolumn{2}{c}{Geometry (OakInk2 OOD)} & \multicolumn{3}{c}{Tactile (OpenTouch OOD)} & \multicolumn{2}{c}{Gloved (HumanTouch)} & \multicolumn{1}{c}{Bare (Glove2Hand)}\\
\cmidrule(lr){2-3}\cmidrule(lr){4-6}\cmidrule(lr){7-8}\cmidrule(l){9-9}
Recipe & MPJPE (mm) $\downarrow$ & SIF EPE (mm) $\downarrow$
 & AUROC (\%) $\uparrow$ & cIoU\textsuperscript{a} (\%) $\uparrow$ & vIoU (\%) $\uparrow$
 & Wrist (mm) $\downarrow$ & PA-MPJPE (mm) $\downarrow$ & cIoU\textsuperscript{a} (\%) $\uparrow$\\
\midrule
FeelFormer-Naive & 31.07 / \textbf{56.32} & 20.39 / 51.67 & 85.60 / \textbf{63.08} & 23.84 / 16.12 & \underline{22.01} / 24.13 & \textbf{74.19} & 20.93 & 16.16\\
FeelFormer-Edit & 32.05 / 61.51 & 20.32 / \underline{51.24} & 85.60 / \underline{62.15} & 23.48 / 16.51 & 21.67 / \underline{24.85} & \underline{79.18} & \textbf{17.50} & 22.82\\
FeelFormer-Calb & \textbf{30.25} / \underline{57.95} & \textbf{19.13} / 51.63 & \underline{86.03} / 61.69 & \underline{23.90} / \underline{16.95} & 21.81 / 23.24 & 81.27 & \underline{18.49} & \underline{23.68}\\
\rowcolor{ehiSage!12}
FeelFormer-Full & \underline{30.59} / 59.41 & \underline{19.23} / \textbf{50.67} & \textbf{87.13} / 61.65 & \textbf{25.57} / \textbf{19.15} & \textbf{23.58} / \textbf{25.89} & 89.10 & 18.91 & \textbf{25.20}\\
\specialrule{\heavyrulewidth}{0pt}{\belowbottomsep}
\end{tabular}
\end{table*}

\subsection{Bidirectional appearance pairing}

The availability of a label is coupled to the input appearance. High-quality geometry usually comes from bare-hand reconstructions, whereas measured response comes from gloves. An appearance edit changes which visual cues are present while retaining the original manipulation and its measurements. Swapping appearances exposes the geometry task to gloved hands and the tactile task to bare hands (Fig.~\ref{fig:pairing}B).

\textbf{Same-event editing.}
In Hand2Glove, projected hand geometry or hand detections guide segmentation. A hand mask expanded toward the wrist constrains H3 editing, and a reference image selects a sensor glove style. Multiple styles can be paired with the same event. Glove2Hand uses the tactile recording as its video reference and prompts the editor to preserve hand identity, grasp timing, object motion, and viewpoint while removing the glove. Both directions inherit the source frame indices, labels, camera intrinsics, and parent-group split. Before an edit can be sampled, all four frames must be readable and aligned to the original indices. A global color-deviation screen rejects pairs with an average absolute RGB difference above \(40/255\). Spot checks examine hands, object boundaries, and timing.

\textbf{Dual-view supervision.}
For eligible windows the primary view is edited with probability \(0.25\). A random quarter of each batch uses two views (Fig.~\ref{fig:pairing}C). Edits pair with their originals. Original inputs pair with the same frames under different color augmentation. The views share spatial transforms, calibration, and label coordinates. The primary view receives the full native loss. Auxiliary supervision uses observed contact, wrist and wrist-relative joints on G, and observed active or near-zero response on T.

\textbf{Contact-supervised feature contrast.}
On the final frame we pool and normalize observed vertex features in 16 regions per hand. Regions require at least four observed vertices and 20\% coverage. Contact requires four active vertices and 25\% of the observed region. Zero active vertices define noncontact. We drop intermediate states.

We apply supervised contrast \citep{khosla2020supcon} to primary features \(q\). Positive keys \(\mathcal P_q\) match the region and state and come from the paired view or a different recording and source. Negative keys \(\mathcal N_q\) share the region but differ in state and recording. For stopped-gradient second-view keys and \(\tau=.15\),
\begin{equation}
 \ell_q=-\frac{1}{|\mathcal P_q|}\sum_{p\in\mathcal P_q}
 \log\frac{\exp(q^\top p/\tau)}
 {\sum_{k\in\mathcal P_q\cup\mathcal N_q}\exp(q^\top k/\tau)} .
 \label{eq:contrast}
\end{equation}
We balance the mean over active and inactive queries with both kinds of keys. Calibrated augmentation draws intrinsics from measured devices, reflects the input with corresponding labels, and compares decoded outputs in the transformed coordinates with equivariance loss \(\mathcal L_{\rm eq}\).
\begin{equation}
 \mathcal L=\mathcal L_{\mathrm{native}}+.05\,\mathcal L_{\rm eq}
 +.10\,\mathcal L_{\mathrm{aux}}+\beta\,\mathcal L_{\mathrm{contrast}} .
 \label{eq:loss}
\end{equation}
We ramp \(\beta\) to 0.05 over 1,000 updates and set \(\beta=0\) in the contrast ablation.

\raggedbottom
\section{Experiments}
\label{sec:eval}

\begin{figure*}[tp]
  \centering
  \includegraphics[scale=0.25]{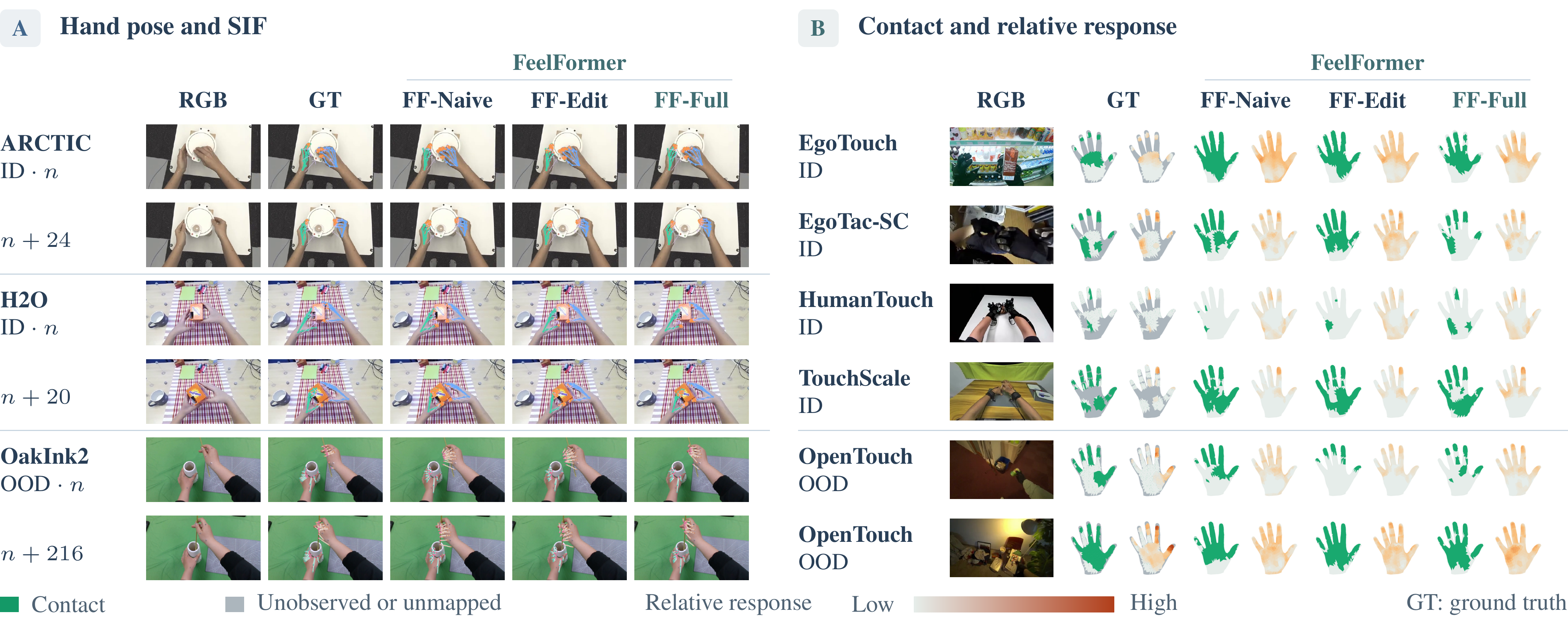}\space\space
  \caption{\textbf{Held-out hand--object predictions.}
(A) Camera-space pose and SIF at two times per recording. (B) Contact (left) and relative response (right) for one hand. FF abbreviates FeelFormer. ID and OOD follow the public splits.}
  \label{fig:qualitative-held-out}
\end{figure*}

\begin{figure*}[tp]
  \centering
  \includegraphics[scale=0.25]{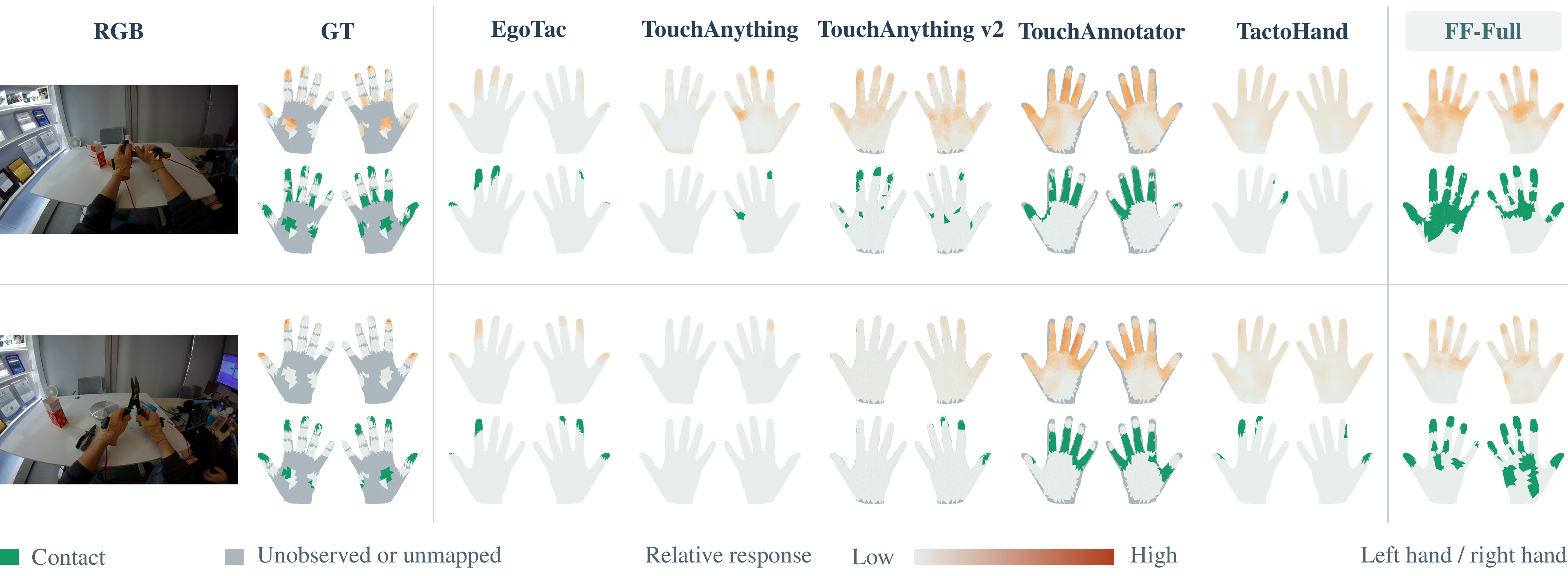}\space\space
  \caption{\textbf{Bilateral tactile predictions on Touch-AoE GT (T).}
Palmar views show response above contact (probability \(\geq 0.5\)). GT shows the measured surface. Gray denotes unmeasured or unsupported regions. FF-Full denotes FeelFormer-Full.}
  \label{fig:qualitative-specialists}
\end{figure*}

\begin{figure*}[!t]
  \centering
  \includegraphics[scale=0.25]{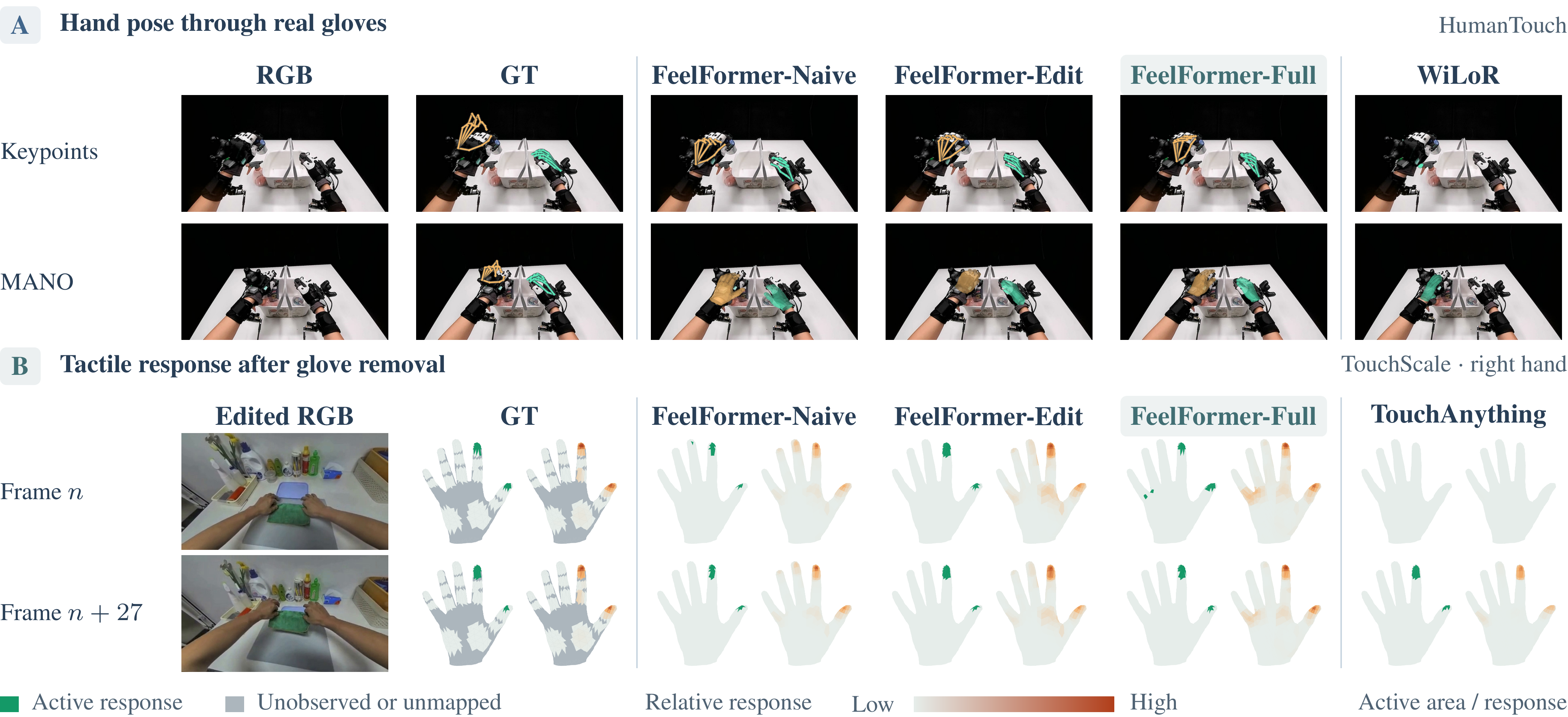}\space\space
  \caption{\textbf{Transfer across hand appearances.}
(A) WiLoR misses one gloved hand per frame. GT shows calibrated joints. (B) TouchAnything underestimates response after glove removal. FeelFormer-Full better matches GT in both settings. Palmar plots show activity (\(>0.1\)) and response.}
  \label{fig:qualitative-appearance}
\end{figure*}

\begin{figure*}[!t]
  \centering
  \includegraphics[scale=0.25]{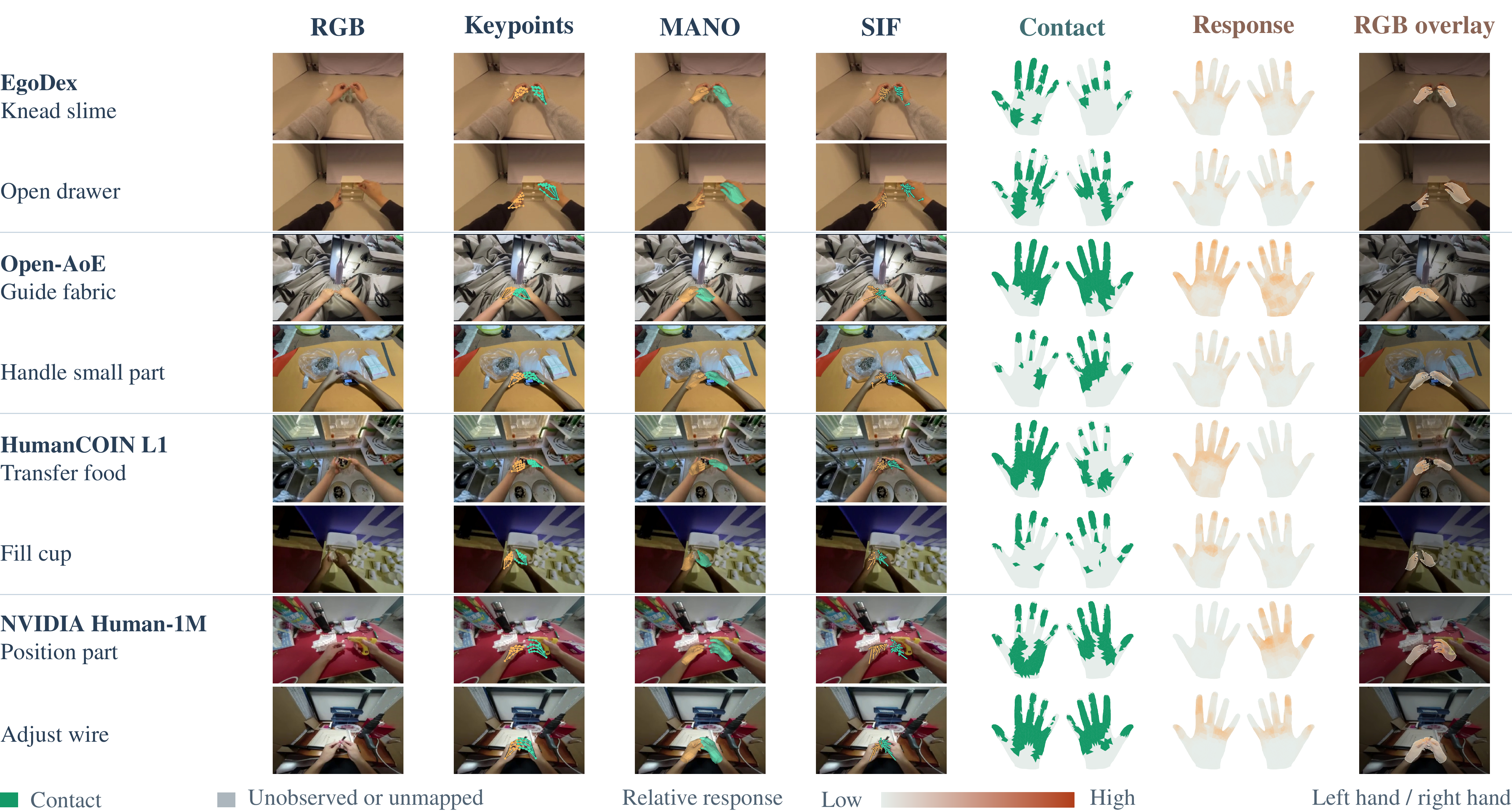}\space\space
  \caption{\textbf{FeelFormer Annotations on in-the-wild video.}
These estimates serve as targets for video pretraining. The last column projects response onto outlined hand meshes over dimmed RGB, with fixed contrast across clips. Each row shares a frame and crop. Uncalibrated clips use a nominal camera.}
  \label{fig:qualitative-pseudo-labels}
\end{figure*}

\begin{figure*}[tp]
  \centering
  \includegraphics[scale=0.25]{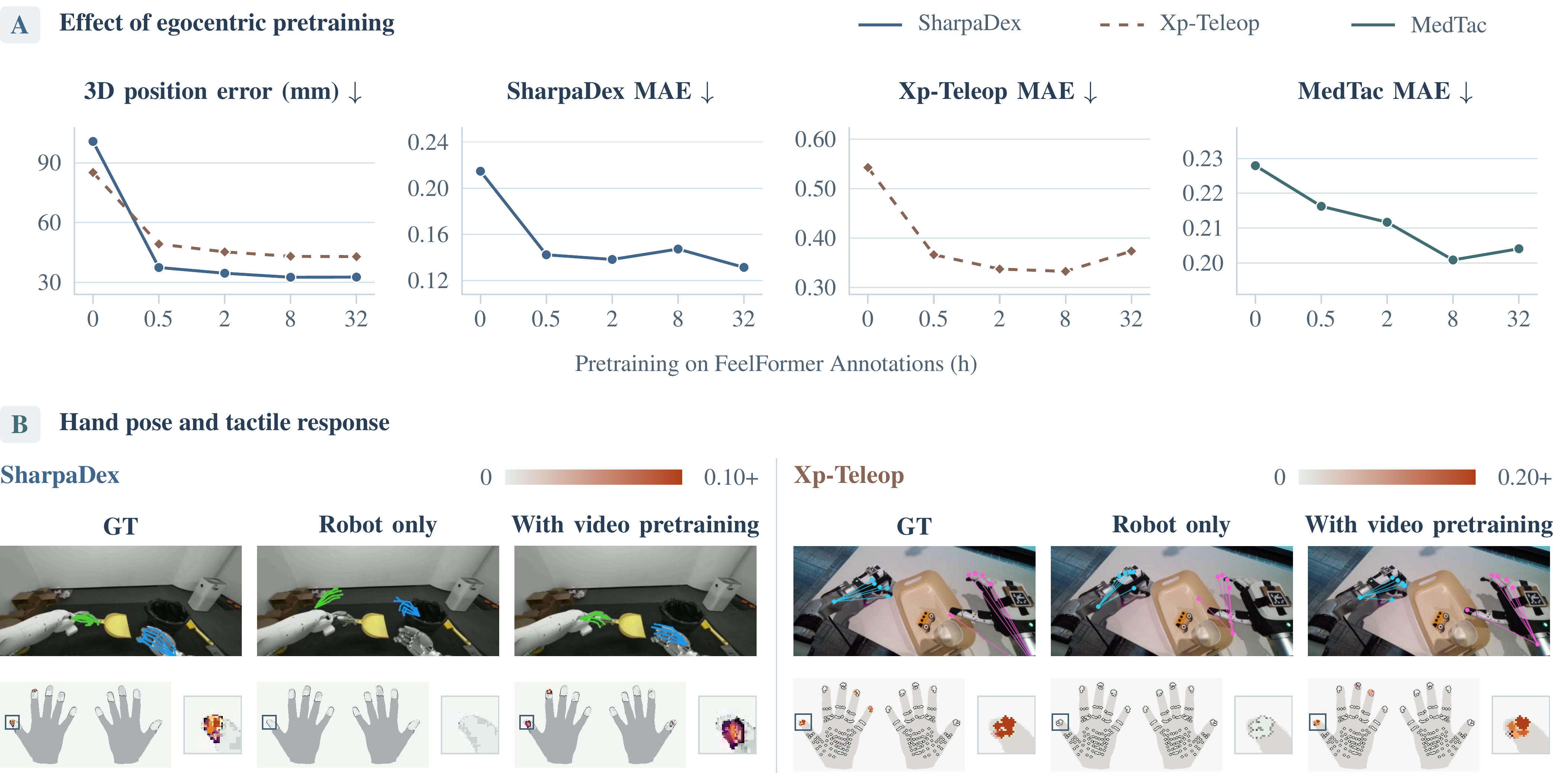}\space\space
  \caption{\textbf{Transfer to dexterous robot hands.}
  (A) Held-out 3D position error and tactile response MAE at active sites after 1,000 robot fine-tuning updates. The horizontal axis spaces the tested budgets evenly. 0~h denotes robot-only training.
  (B) Matched pose and tactile response on SharpaDex and Xp-Teleop. Insets show the boxed sensor region.}
  \label{fig:robot-transfer}
\end{figure*}

\subsection{Test protocol}

We split by participant or parent recording, with edits inheriting the original split. In-domain (ID) tests use 527,613 geometry and 2,002,538 tactile frames. Out-of-domain (OOD) tests use OakInk2 (982,707 geometry frames) and OpenTouch (303,339 tactile frames).

We score camera-space and aligned hand pose, SIF, proximity, and measured tactile response. Appendix~\ref{app:eval-metrics} gives the metric definitions, units, and aggregation rules.

For each of 16 regions per hand, \(\bar R_t\) is its observation-weighted mean response. The active flag (\(a_t=1\)) requires vertices above response 0.1 to carry more than 20\% of the observed weight. Hats denote predictions.
\begin{equation}
\operatorname{cIoU}=\frac{\sum_t a_t\widehat a_t}
 {\sum_t\max(a_t,\widehat a_t)},\quad
\operatorname{vIoU}=\frac{\sum_t\min(\bar R_t,\widehat{\bar R}_t)}
 {\sum_t\max(\bar R_t,\widehat{\bar R}_t)}.
\label{eq:response-metrics}
\end{equation}
Table~\ref{tab:ablation} uses the regional cIoU above, with response $>0.1$ on both maps. Table~\ref{tab:specialists} scores vertex overlap on observed support with target $>0$ and prediction $>0.001$. Max cIoU sweeps the prediction threshold and takes the highest averaged score. We weight vertices by observation, average over regions and recording groups, and omit zero unions. ID tactile sources have equal weight. Touch-AoE GT response uses one 99.5th-percentile scale across all 406 tactile recordings.

Cross-appearance tests use 10,000 frames each from gloved HumanTouch (100 recordings) and edited Glove2Hand (141 parent clips), with calibrated kinematic and measured tactile references, respectively. We assess geometry through real gloves with wrist error and PA-MPJPE, and tactile response on edited bare hands with cIoU (Table~\ref{tab:ablation}). Appendix~\ref{app:eval} reports all metrics.

\subsection{Human-video results}

We compare four variants at 308,256 updates (Table~\ref{tab:ablation}). FeelFormer-Naive uses original videos. The successive recipes add edited videos (FeelFormer-Edit), calibrated augmentation (FeelFormer-Calb), and dual-view supervision with regional contrast (FeelFormer-Full).

\textbf{Hand pose and interaction geometry.}
FeelFormer-Full reduces SIF EPE on ID (20.39 to 19.23\,mm) and OakInk2 (51.67 to 50.67\,mm). On OakInk2 it raises SIF Acc@50 from 72.76\% to 74.98\%, compared with 64.65\% for SIF-R50. Camera-space MPJPE rises from 56.32 to 59.41\,mm, showing that relative interaction geometry improves independently of global pose. WiLoR and HaWoR provide pose references \citep{wilor2025,hawor2025}. On Touch-AoE GT, FeelFormer-Naive has the lowest proximity ADE (17.83\,mm), and TactoHand has the highest proximity Acc@10 (45.60\%) \citep{tactohand2026}.

\textbf{Measured contact and response.}
FeelFormer-Full increases contact AP from 70.81 to 73.15\% on ID and from 81.80 to 82.50\% on OpenTouch in Table~\ref{tab:specialists} \citep{egotac2026,touchanything2026,touchannotator2026,tactohand2026}. It also leads all three splits in response vIoU (23.58\%, 25.89\%, and 12.57\%). On Touch-AoE GT, FeelFormer-Naive retains higher contact AP and Max cIoU, and TactoHand leads cIoU at 0.001 (12.47\%).

\textbf{Geometry and touch across frames.}
Figure~\ref{fig:qualitative-held-out}A shows how SIF vectors follow the object as each grasp changes. Table~\ref{tab:specialists}A measures this behavior on held-out sequences and reports pose error before and after Procrustes alignment.

Figures~\ref{fig:qualitative-held-out}B and~\ref{fig:qualitative-specialists} show how contact and response can differ. Predictions can locate touch yet spread load across the wrong fingers. FeelFormer-Full recovers more measured finger response on common support. The full outputs show activity beyond the measured surface.

\textbf{Transfer across hand appearances.}
In Fig.~\ref{fig:qualitative-appearance}A, WiLoR~\citep{wilor2025} misses one of the gloved hands and mislocalizes the other in both examples. After glove removal, TouchAnything~\citep{touchanything2026} predicts no active response in the first frame and weak response at measured contacts in the second. FeelFormer-Full recovers both gloved hand poses and better localizes the measured response on the edited bare hand.

\textbf{What the paired views add.}
Among the completed recipes, FeelFormer-Edit has the lowest gloved PA-MPJPE (17.50\,mm), and FeelFormer-Full gives the highest edited bare-hand response cIoU (25.20\%). FeelFormer-Naive has the lowest camera-space wrist error (74.19\,mm, Table~\ref{tab:ablation}).

With dual-view supervision fixed (Table~\ref{tab:app-cross-controls}), regional contrast reduces gloved wrist error (94.82 to 80.38\,mm) and raises edited bare-hand cIoU (24.38 to 25.35\%).

FeelFormer Annotations (Fig.~\ref{fig:qualitative-pseudo-labels}) serve as pretraining targets in Sec.~\ref{sec:transfer}. Pose and SIF describe hand configuration and where the object lies relative to the hand surface.

Contact identifies where the model predicts touch. Relative response distinguishes stronger and weaker regions on the same hand surface, making differences between grasps visible.

Predicted response is stronger on the left during food transfer and on the right during part positioning. The palm views expose this difference when the hands overlap in RGB.

These clips lack tactile measurements. Held-out robot data with measured tactile response let us test the value of these annotations for pretraining.

\linespread{1}\selectfont
\subsection{Transfer to Dexterous Robot Hands}
\label{sec:transfer}

\textbf{Video annotation and pretraining.}
We use FeelFormer to annotate approximately 500 hours of egocentric video from each of four sources: EgoDex~\citep{egodex2026}, Open-AoE~\citep{openaoe2026}, HumanCOIN L1~\citep{humancoin2026}, and the public subset of NVIDIA Human-1M~\citep{human1m2026}. FeelFormer Annotations provide 2,000 hours of estimated geometry and touch (Fig.~\ref{fig:qualitative-pseudo-labels}). We pretrain separate models on 0.5, 2, 8, and 32 hours of our annotated video. Pretrained variants share a V-JEPA 2.1 ViT-B/16 backbone~\citep{murlabadia2026vjepa21}. The robot-only baseline goes straight to fine-tuning on robot demonstrations.

\textbf{Robot transfer and evaluation.}
We evaluate transfer on SharpaDex~\citep{sharpadex2026} (Sharpa Wave hands), Xp-Teleop~\citep{liu2026ropedia} (Inspire RH56DFX hands), and MedTac~\citep{medtac2026} (Inspire FTP hands).
SharpaDex provides optical tactile measurements at the fingertips, whereas Xp-Teleop and MedTac provide tactile arrays on the fingers and palms.
For each dataset, we fine-tune all variants for 1,000 updates on the same robot demonstrations and evaluate the final checkpoints on the same held-out test set.
We test on 620 SharpaDex episodes from 31 held-out tasks, 106 Xp-Teleop segments from held-out recordings, and 168 MedTac episodes held out in contiguous blocks.
We report mean 3D joint position error (mm) for SharpaDex and mean 3D wrist and fingertip position error (mm) for Xp-Teleop.
On all three datasets, we report tactile response MAE at active sensor sites after per-dataset normalization.
Figure~\ref{fig:robot-transfer} compares the held-out results and shows matched hand-pose and tactile-response predictions on SharpaDex and Xp-Teleop. Figure~\ref{fig:overview}F shows an additional SharpaDex example.

\textbf{Results.}
All four models pretrained on FeelFormer Annotations reduce 3D position error on both datasets with pose references and lower active-site response MAE on all three robot datasets. Both errors generally decrease as the number of annotated video hours grows.

The largest drop in position error comes from the first 0.5\,h of video (Fig.~\ref{fig:robot-transfer}A). The tactile curves respond differently to additional video. SharpaDex attains its lowest active-site MAE at 32\,h, while Xp-Teleop and MedTac reach their minima at 8\,h. In the Xp-Teleop example in Fig.~\ref{fig:robot-transfer}B, video pretraining recovers the localized response in the inset that the robot-only model underestimates.

\section{Conclusion}

Touch-AoE connects approach geometry, contact, and load on a shared hand surface. Bidirectional appearance pairing carries measured labels between bare and gloved views. Learning from the pairs improves gloved hand alignment and edited bare-hand response over training on real views alone. FeelFormer Annotations scale to external video, where pose, interaction, and touch become pretraining targets. With the same robot fine-tuning data, the transferred backbone improves both hand pose and fingertip response prediction on a physical dexterous hand.

\section*{Acknowledgments}
We thank Yuanpeng~{\fontencoding{T1}\selectfont Lü}, Ling~Li, Teng~Guan, Lanfeng~Wu, Mengmeng~Liu, Yanle~Wang, and Baoyue~Xu for building the motion capture and tactile sensing systems and collecting the data for Touch-AoE GT.

\endgroup

\clearpage
\begingroup
\pdfbookmark[0]{References}{references}
\providecommand{\doi}[1]{doi: \href{https://doi.org/#1}{\nolinkurl{#1}}}

\par
\endgroup

\clearpage
\appendices

\section{Data construction and instrumented acquisition}
\label{app:data}

\begin{figure*}[tp]
  \centering
  \includegraphics[scale=0.25]{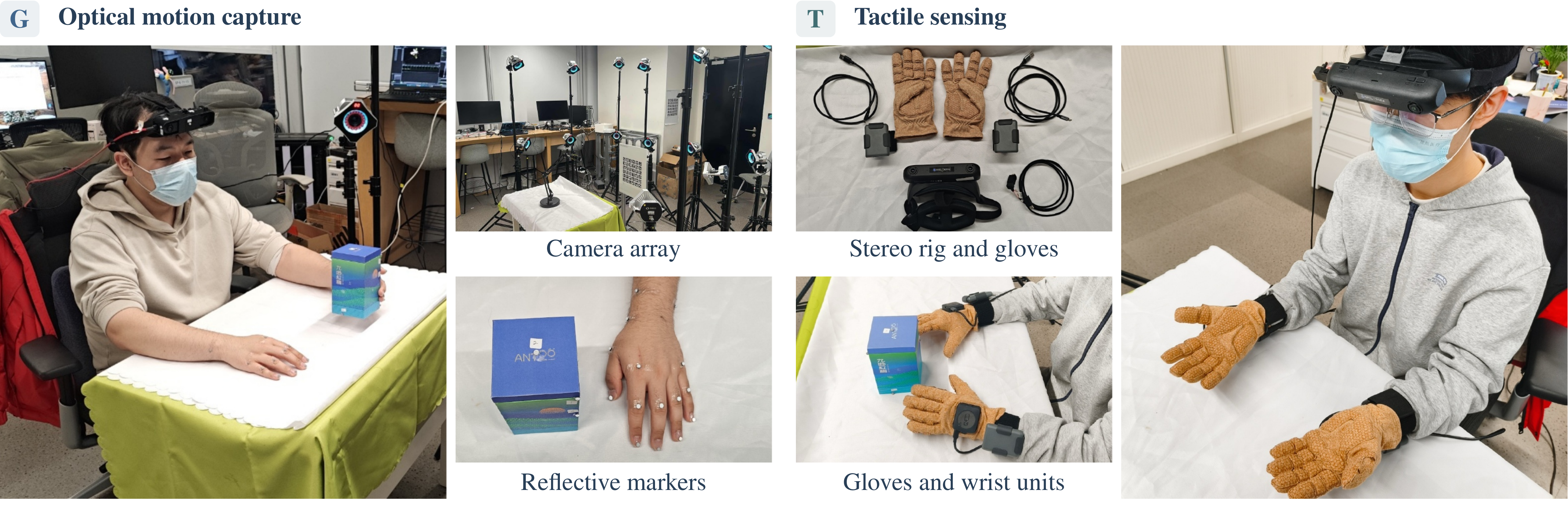}
  \caption{Capture setups for Touch-AoE GT. Both setups use a head-mounted stereo camera. For G, optical cameras track reflective markers on the hands and objects. For T, gloves measure tactile responses across the fingers and palms. Fig.~\ref{fig:data-benchmark} shows sample frames and annotations for both tracks.}
  \label{fig:app-capture-systems}
\end{figure*}

\subsection{Public sources and EHI mapping}

Table~\ref{tab:source-hours} lists the public datasets by track and split role. A frame-equivalent hour is 108,000 frame positions at 30~Hz. The public splits contain about 31.65 million frame positions (293.0 equivalent hours), including 254.1 hours for training. We reserve OakInk2 and OpenTouch in full for geometry and tactile OOD evaluation, respectively. The other 12 sources supply public training and ID splits. Tactile training uses HumanTouch, TouchScale, EgoTac-SC, EgoTouch, and \href{https://huggingface.co/datasets/Tachin-TachinTech/TachinGlove_Pro-E}{TachinGlove EMF}. Touch-AoE GT is counted separately.

\begin{table}[tbp]
  \centering
  \caption{Public data sources, frame-equivalent hours, and share within each track.}
  \label{tab:source-hours}
  \small
  \setlength{\tabcolsep}{3.5pt}
  \begin{tabular}{@{}lllrr@{}}
    \toprule
    Track & Dataset & Split role & Hours & Share \\
    \midrule
    Geometry & OakInk2~\citep{oakink22024} & OOD only & 9.1 & 30.7\% \\
    & HOT3D~\citep{hot3d2025} & Train and ID & 9.0 & 30.4\% \\
    & SHOW3D~\citep{show3d2026} & Train and ID & 3.3 & 11.0\% \\
    & TACO~\citep{taco2024} & Train and ID & 3.2 & 10.6\% \\
    & ARCTIC~\citep{arctic2023} & Train and ID & 1.5 & 5.1\% \\
    & H2O~\citep{h2o2021} & Train and ID & 1.1 & 3.6\% \\
    & HOI4D~\citep{hoi4d2022} & Train and ID & 1.0 & 3.5\% \\
    & HRDexDB~\citep{hrdexdb2026} & Train and ID & 0.9 & 3.0\% \\
    & HO-Cap~\citep{hocap2025} & Train and ID & 0.6 & 2.1\% \\
    \midrule
    Tactile & HumanTouch~\citep{humantouch2026} & Train and ID & 115.6 & 43.9\% \\
    & TouchScale~\citep{touchscale2026} & Train and ID & 90.6 & 34.4\% \\
    & EgoTac-SC~\citep{egotac2026} & Train and ID & 34.5 & 13.1\% \\
    & EgoTouch~\citep{touchanything2026} & Train and ID & 19.8 & 7.5\% \\
    & OpenTouch~\citep{opentouch2025} & OOD only & 2.8 & 1.1\% \\
    \bottomrule
  \end{tabular}
\end{table}

\textbf{Geometry mapping.} We align the hand model and object surface to the Ego camera. The nearest point on the posed object surface defines the SIF endpoint for each fixed MANO anchor. The distance from the hand surface to the object surface and a source-specific threshold define geometric Contact. Hand pose, SIF, and Contact retain separate validity masks. For HOT3D, we reproject the fisheye RGB and labels consistently into a $512\times288$ pinhole view, update intrinsics and valid image support, and retain the original frame indices and timestamps.

\textbf{Tactile mapping.} We map native sensor channels onto the 778 MANO vertices per hand and retain their contribution weights, valid support, and native or proxy Contact definitions. For example, 320 HumanTouch channels map to 364 candidate vertices per hand. We reuse the published response scales when available and fit the remaining scales on training data. The validity mask distinguishes measured zero responses from unobserved vertices.

\begin{figure*}[tp]
  \centering
  \includegraphics[scale=0.25]{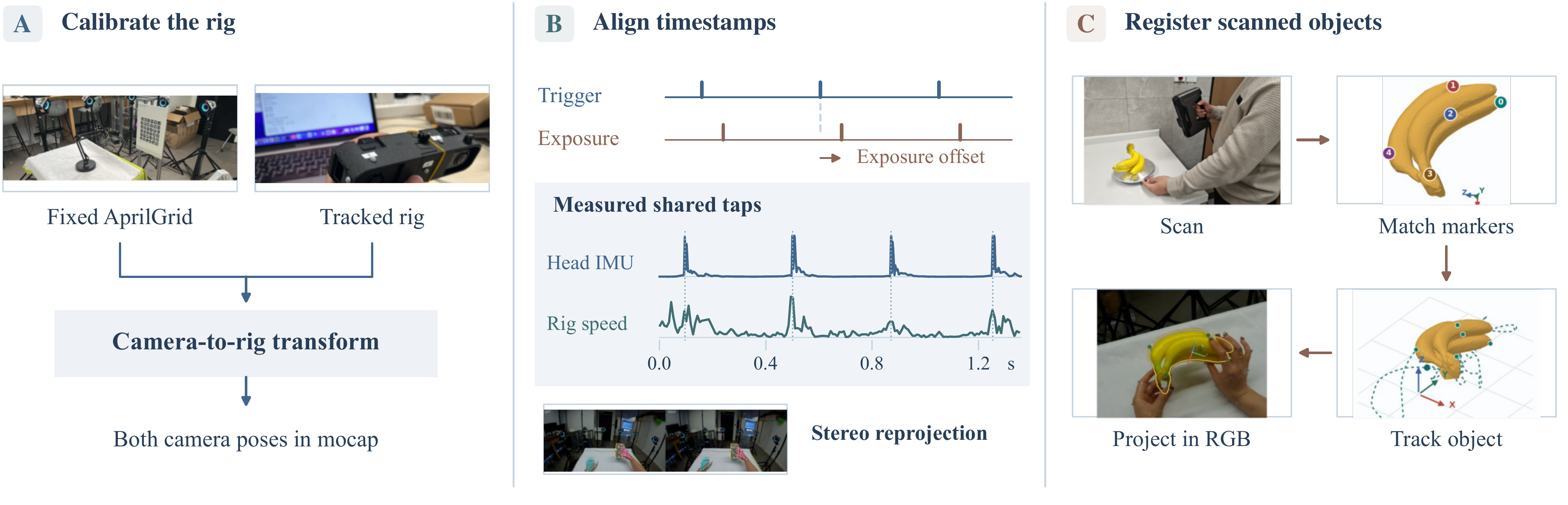}
  \caption{Geometry capture and alignment. (A) The fixed AprilGrid and tracked rig establish both camera poses in the motion-capture frame. (B) We refine the exposure offset and check stereo reprojections. The IMU and motion-capture traces show measured shared taps. (C) Matching scan and rigid-body markers lets us project the tracked object mesh into RGB.}
  \label{fig:app-geometry-rig}
\end{figure*}

\subsection{Touch-AoE GT capture and alignment}
\label{app:capture}

The two tracks of Touch-AoE GT contain separate interactions (Fig.~\ref{fig:app-capture-systems}). For G, we use 16 CHINGMU MC series optical motion capture cameras~\citep{chingmuMC} to track markers on the hands, objects, and head rig. Each camera records at $2048\times2048$ pixels and 120~Hz. We derive hand-to-object distances from tracked poses. For T, we measure local responses with \mbox{TachinGlove\_Pro-E} and \mbox{TachinGlove\_Snap} gloves~\citep{tachinEIG}. Inferring either label from the other would conflate proximity with load. We therefore evaluate each field only on the track that measures it. Counting each stereo pair once gives 2,592,053 pairs (24.00~h) across 645 recordings.

\subsubsection{Geometry track}
\textbf{Joint stereo and motion-capture calibration.}
To project tracked hands and objects into both cameras, we recover the optical centers and orientations of the left and right cameras in the motion-capture frame (Fig.~\ref{fig:app-geometry-rig}A). We estimate the left-camera pose from fisheye images of a fixed AprilGrid using PnP at multiple stationary rig poses. We pair these estimates with the corresponding poses of the seven-marker rig tracked by motion capture to estimate the fixed camera-to-rig transform. The stereo extrinsics and the tracked rig pose then give both camera poses at each timestamp.

\textbf{Temporal alignment and validation.}
Camera frames and motion-capture samples have separate clocks, and image exposure can lag the trigger. A timing error therefore produces larger spatial errors during fast motion. We initialize the time offset from device timing and rig motion, then refine it by minimizing the reprojection error between tracked static image features and the projections of their stereo-triangulated 3D points. We interpolate the motion-capture poses at the timestamps of each eye. We cross-check timing against shared taps in the head-rig IMU and tracked rig motion and inspect stereo reprojections of the tracked hands and objects (Fig.~\ref{fig:app-geometry-rig}B). We compute the recording-level median static-point residual on 7,166 held-out stereo windows at $640\times400$. Refining the offset reduces the P50 from 1.65 to 0.73~px and the P90 from 4.69 to 1.17~px.

\textbf{Object scanning and registration.}
We scan each object from multiple viewpoints, including its underside, to obtain a metric surface mesh. We match marker centers on the mesh to their counterparts on the tracked rigid object and use the Kabsch algorithm to estimate the fixed scan-to-object transform. The tracked object pose then places the mesh in the motion-capture frame at each timestamp. The banana example in Fig.~\ref{fig:app-geometry-rig}C uses five markers and has a 4.16~mm RMS marker-registration residual.

\textbf{Labels and evaluation frames.}
At each left-camera timestamp, we fit MANO to the 21 reconstructed joints of each hand. SIF points from each surface anchor to the nearest point on the registered mesh. We mark vertices at most 10~mm from the object surface as geometric Contact. We retain synchronized stereo pairs with valid images, camera and object poses, and both hands' joint tracks. For SIF, we also require the anchor and its corresponding object point to project inside the evaluation image.

\begin{figure*}[tp]
  \centering
  \includegraphics[width=\linewidth]{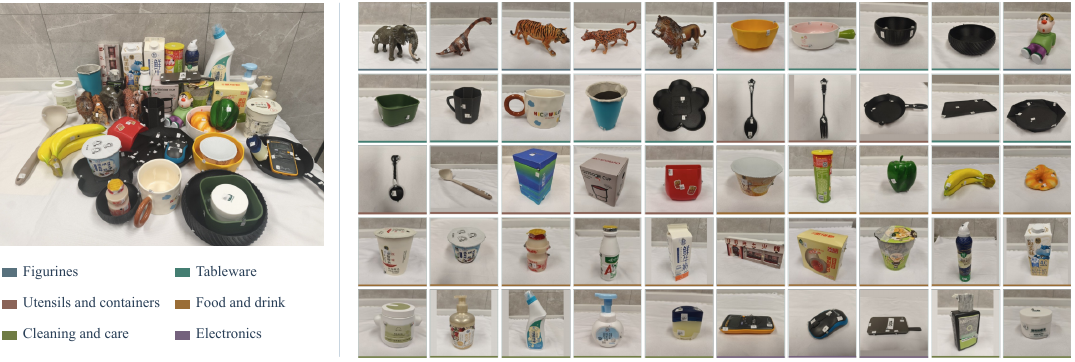}
  \caption{Geometry capture objects. Left, the group photograph. Right, the 50 catalogued objects, with color strips for six categories. The geometry track covers 47 registered objects and 148 scene--object combinations.}
  \label{fig:app-capture-objects}
\end{figure*}

\textbf{Object and interaction coverage.}
The 50 photographed objects in Fig.~\ref{fig:app-capture-objects} span figurines, tableware, utensils and containers, food and drink, cleaning and personal-care products, and electronics. Variations in size and shape support fingertip pinches, palm support, and bimanual grasps. The geometry track covers 47 registered objects and 148 scene--object combinations from 239 recordings across 11 capture days. We retain up to five minutes per recording at native frame boundaries, yielding 1,275,765 frames and 11.81 effective hours.

\subsubsection{Tactile track}
\begin{figure*}[tp]
  \centering
  \includegraphics[scale=0.25]{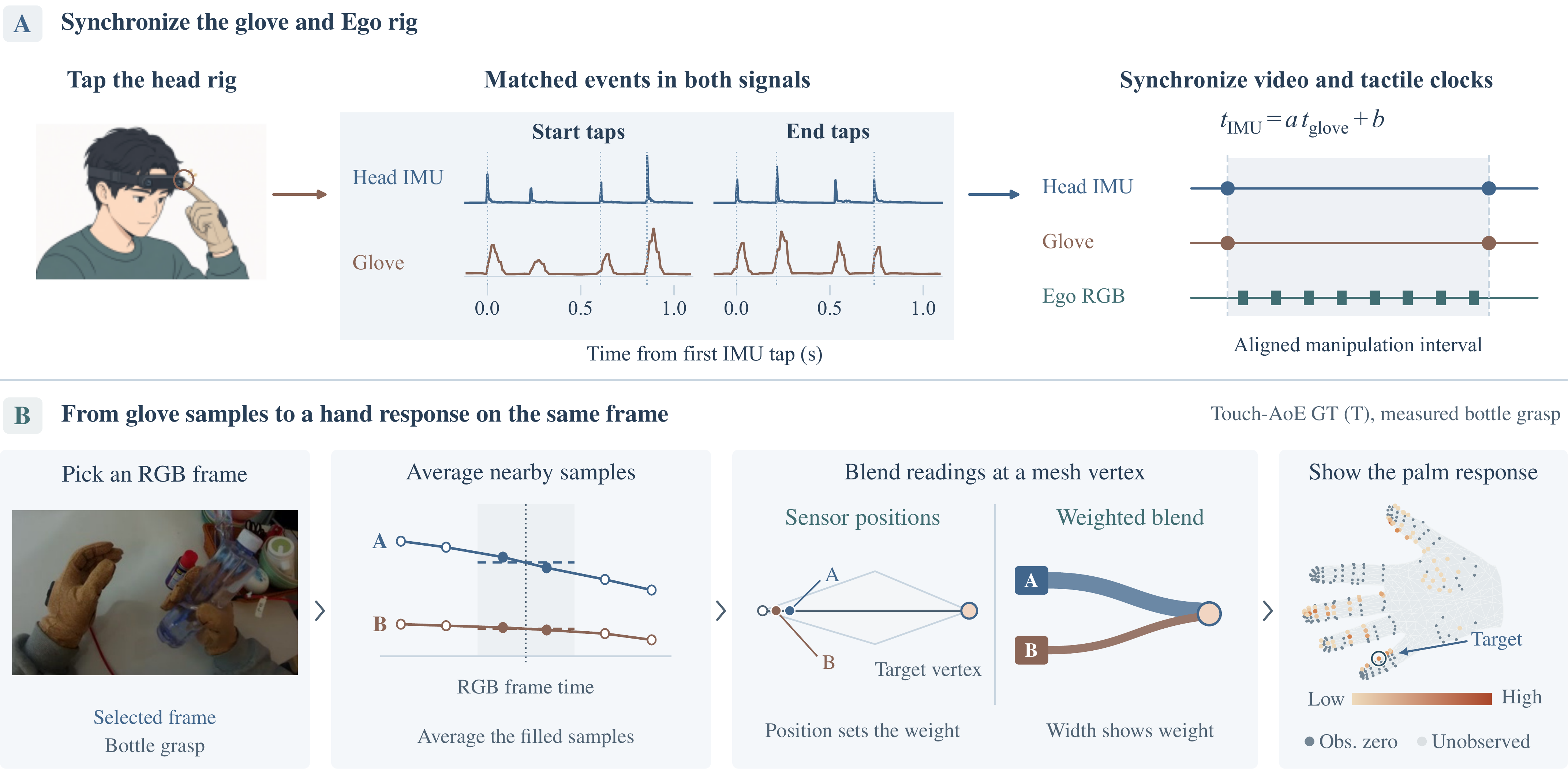}\par\bigskip
  \caption{Tactile synchronization and EHI labels. (A) Start and end taps align the head IMU and glove clocks. (B) Each sensor's frame average contributes to the circled palm vertex. Path width shows its fixed spatial weight.}
  \label{fig:app-tactile-rig}
\end{figure*}

\textbf{Visual--tactile synchronization.}
We align camera and glove samples using host timestamps when they share a clock. For separate clocks, the operator taps the head rig before and after manipulation (Fig.~\ref{fig:app-tactile-rig}A). We match tap onsets in the glove signal and the head IMU and fit an affine clock map for each recording.

\textbf{Timing validation.}
Across 104 recordings with shared tap events, we hold out each of 759 matched taps in turn, refit the clock map using the remaining taps in that recording, and measure the absolute difference between the predicted and observed IMU onset times. The median residual is 5.09~ms and the 95th percentile is 18.81~ms (Fig.~\ref{fig:data-benchmark}). This check measures glove--IMU alignment at the taps. It does not establish absolute camera exposure timing.

\textbf{Calibration and labels.}
We use the default glove calibration where available. To approximate it offline from raw channels, we compute $\max(m-20,0)/1999$, where $m$ is the median of the current and two preceding readings. We assign each sample to the nearest left frame within $1/60$~s and average each channel. The glove-to-MANO registration projects each sensor to a palmar triangle and assigns barycentric shares to its vertices. At each of the 252 observed vertices per hand, we normalize the incoming shares to sum to one and use them to average the contributing channel readings (Fig.~\ref{fig:app-tactile-rig}B). Positive values define sensor Contact. We divide the mapped values by 5.75037527 and clip to $[0,1]$ for Response.

\textbf{Selection and coverage.}
After removing synchronization taps, we trim 150 frames at each end of the eligible interval. We select one continuous window per recording, favoring the middle of the action while retaining natural pauses and releases. Each frame requires samples from both hands and stereo timestamps within $1/30$~s. We exclude windows with left-camera gaps above 60~ms. The tactile track contains 1,316,288 frames from 406 recordings (12.19~h at 30~Hz), spanning tasks from handling cookware to manipulating small parts.

\textbf{Worked bottle example.}
Glove channels 774 (A) and 775 (B) project 0.1313 and 0.0653 of the way from vertex 598 to 626. Their normalized shares and RGB frame 3119 means give \(0.668(1.400)+0.332(0.561)\approx1.121\), or 0.195 after response scaling. The palm display spans 0 to 0.4.

\section{Evaluation protocols and additional results}
\label{app:eval}
\subsection{Public and independent evaluation}

The public ID validation set contains 198,284 geometry and 196,378 tactile target frames. The public test counts are given in the main text. All clips derived from a parent recording retain its split. Evaluation scores the last frame of a causal four-frame window and counts each target once. Response metrics use the source's observed support and normalization. A missing measurement is excluded from scoring. For the independent tracks, the reported joint predictors use rectified left-camera images at \(512\times288\) with matching intrinsics. We assess hand pose, SIF, and distance-derived contact on the geometry track, and sensor contact and relative response on the tactile track.

\subsection{Metric definitions and aggregation}
\label{app:eval-metrics}

\textbf{Hand pose and interaction geometry.}
MPJPE and MPVPE average Euclidean joint and vertex errors in camera coordinates. PA-MPJPE aligns the joints by Procrustes before scoring. SIF EPE measures the Euclidean error of the directed vector. For SIF predictors, proximity is the vector magnitude at each anchor. ADE averages the absolute distance error, and ADE-100 caps both distances at 100\,mm before computing the error. Acc@10/50 gives the fraction of vector errors (SIF) or distance errors (proximity) within 10/50\,mm. Proximity Accel. averages \(\lvert e_{t+1}-2e_t+e_{t-1}\rvert/(0.1\,\mathrm{s})^2\) for signed distance errors on valid 10\,Hz triplets. ARCTIC, H2O, HOCap, and OakInk2 use their nominal 30\,fps time bases. The cross-appearance pose results also report wrist translation and rotation errors. Coverage gives the fraction of eligible hands scored.

\textbf{Contact ranking.}
We rank the continuous contact scores against measured binary contact on observed vertices, pooling both hands within each frame and using the native observation weights. AUROC measures how well positive vertices rank above negatives. AP sums precision over successive recall increments, while AUPRC uses trapezoidal integration of the precision--recall curve. We average the per-frame values within each source. AUROC requires both classes, and AP and AUPRC require at least one positive.

\textbf{Relative response.}
Fixed cIoU pools weighted vertex intersections and unions over frames within each hand region and recording. Positive ground-truth response defines contact and the prediction threshold is 0.001. Max cIoU reports the highest aggregated value over a sweep of prediction thresholds with the same ground truth. Regional cIoU first reduces each region to one active flag per frame using the 0.1 response threshold and the weighted active fraction in Sec.~\ref{sec:eval}. Response vIoU compares the time series of weighted regional means using Eq.~\eqref{eq:response-metrics}. Overlap scores omit zero unions and average over supported regions and recording groups. MAE is the weighted mean absolute response error. RMSE is the square root of the weighted mean squared response error. ID results weight sources equally. Touch-AoE GT response uses one scale set by the 99.5th percentile across all 406 tactile recordings.

\subsection{Full results and baseline coverage}

On Touch-AoE GT, FeelFormer-Naive gives the lowest SIF EPE (31.73\,mm) and highest SIF Acc@50 (85.37\%). FeelFormer-Full achieves the highest tactile response vIoU (12.57\%). Tables~\ref{tab:app-bench} and~\ref{tab:app-full-ablation} expand the main results. Table~\ref{tab:app-tactohand} reports TactoHand auxiliary metrics.

\begin{table*}[tp]
\centering\footnotesize
\setlength{\tabcolsep}{1.35pt}
\renewcommand{\arraystretch}{1.02}
\caption{Full results on ID, OOD, and Touch-AoE GT (AoE). \textbf{Bold} marks first and \underline{underlining} second.}
\label{tab:app-bench}
\begin{tabularx}{\linewidth}{@{}p{64pt}*{18}{>{\centering\arraybackslash}X}@{}}
\toprule
\multicolumn{19}{@{}l}{\textbf{A. Hand pose and SIF}}\\[2pt]
 & \multicolumn{3}{c}{MPJPE (mm) $\downarrow$} & \multicolumn{3}{c}{PA-MPJPE (mm) $\downarrow$} & \multicolumn{3}{c}{MPVPE (mm) $\downarrow$} & \multicolumn{3}{c}{SIF EPE (mm) $\downarrow$} & \multicolumn{3}{c}{Acc@10 (\%) $\uparrow$} & \multicolumn{3}{c}{Acc@50 (\%) $\uparrow$}\\
\cmidrule(lr){2-4} \cmidrule(lr){5-7} \cmidrule(lr){8-10} \cmidrule(lr){11-13} \cmidrule(lr){14-16} \cmidrule(lr){17-19}
Method & ID & OOD & \textcolor{ehiBlue}{\textbf{AoE}} & ID & OOD & \textcolor{ehiBlue}{\textbf{AoE}} & ID & OOD & \textcolor{ehiBlue}{\textbf{AoE}} & ID & OOD & \textcolor{ehiBlue}{\textbf{AoE}} & ID & OOD & \textcolor{ehiBlue}{\textbf{AoE}} & ID & OOD & \textcolor{ehiBlue}{\textbf{AoE}}\\
\midrule
WiLoR & 58.04 & 65.10 & \textbf{54.07} & 7.12 & \textbf{6.87} & \textbf{9.79} & 58.17 & 64.70 & \textbf{54.47} & \textendash & \textendash & \textendash & \textendash & \textendash & \textendash & \textendash & \textendash & \textendash\\
HaWoR & 52.12 & 66.47 & \underline{72.94} & 7.93 & 7.59 & \underline{10.07} & 51.97 & 65.55 & \underline{72.43} & \textendash & \textendash & \textendash & \textendash & \textendash & \textendash & \textendash & \textendash & \textendash\\
SIF-R50 & \textendash & \textendash & \textendash & \textendash & \textendash & \textendash & \textendash & \textendash & \textendash & 26.36 & 61.79 & 39.79 & 32.67 & \underline{14.77} & \textbf{17.52} & 88.93 & 64.65 & 78.21\\
EHI-joint-v2\textsuperscript{a} & \textendash & \textendash & 114.02 & \textendash & \textendash & 10.16 & \textendash & \textendash & 113.14 & \textendash & \textendash & 34.58 & \textendash & \textendash & 12.85 & \textendash & \textendash & 81.56\\
\addlinespace[2pt]
FeelFormer-Naive & \underline{31.07} & \textbf{56.32} & 106.34 & \underline{6.80} & 7.74 & 10.40 & \underline{30.94} & \textbf{55.91} & 105.77 & \underline{20.39} & \underline{51.67} & \textbf{31.73} & \underline{38.20} & 14.62 & 12.86 & \underline{93.38} & \underline{72.76} & \textbf{85.37}\\
\rowcolor{ehiSage!12}
FeelFormer-Full & \textbf{30.59} & \underline{59.41} & 94.16 & \textbf{6.79} & \underline{7.49} & 10.30 & \textbf{30.45} & \underline{59.17} & 93.76 & \textbf{19.23} & \textbf{50.67} & \underline{32.72} & \textbf{40.43} & \textbf{16.17} & \underline{14.00} & \textbf{94.04} & \textbf{74.98} & \underline{84.58}\\
\end{tabularx}
\par\smallskip
\begin{tabularx}{\linewidth}{@{}p{64pt}*{15}{>{\centering\arraybackslash}X}@{}}
\toprule
\multicolumn{16}{@{}l}{\textbf{B. Hand--object proximity}}\\[2pt]
 & \multicolumn{3}{c}{ADE (mm) $\downarrow$} & \multicolumn{3}{c}{ADE-100 (mm) $\downarrow$} & \multicolumn{3}{c}{Acc@10 (\%) $\uparrow$} & \multicolumn{3}{c}{Acc@50 (\%) $\uparrow$} & \multicolumn{3}{c}{Accel. (m/s$^2$) $\downarrow$}\\
\cmidrule(lr){2-4} \cmidrule(lr){5-7} \cmidrule(lr){8-10} \cmidrule(lr){11-13} \cmidrule(lr){14-16}
Method & ID & OOD & \textcolor{ehiBlue}{\textbf{AoE}} & ID & OOD & \textcolor{ehiBlue}{\textbf{AoE}} & ID & OOD & \textcolor{ehiBlue}{\textbf{AoE}} & ID & OOD & \textcolor{ehiBlue}{\textbf{AoE}} & ID & OOD & \textcolor{ehiBlue}{\textbf{AoE}}\\
\midrule
SIF-R50 & 17.42 & 46.97 & 27.71 & 10.37 & 23.09 & 17.76 & 56.10 & 32.01 & 38.03 & 93.51 & 74.65 & 86.88 & 0.920 & 1.036 & 1.180\\
TactoHand\textsuperscript{b} & 16.95 & \textendash & 19.33 & 9.04 & \textendash & \textbf{11.36} & 58.18 & \textendash & \textbf{45.60} & 92.78 & \textendash & 92.24 & 1.038 & \textendash & 0.990\\
\addlinespace[2pt]
FeelFormer-Naive & \underline{11.57} & \underline{34.49} & \textbf{17.83} & \underline{7.55} & \underline{14.32} & 11.59 & \underline{67.09} & \underline{38.72} & \underline{42.20} & \underline{96.97} & \underline{83.43} & \textbf{94.79} & \underline{0.686} & \underline{0.636} & \textbf{0.849}\\
\rowcolor{ehiSage!12}
FeelFormer-Full & \textbf{10.88} & \textbf{34.45} & \underline{18.86} & \textbf{7.41} & \textbf{14.20} & \underline{11.51} & \textbf{68.43} & \textbf{41.06} & 41.95 & \textbf{97.25} & \textbf{83.96} & \underline{93.56} & \textbf{0.638} & \textbf{0.610} & \underline{0.948}\\
\end{tabularx}
\par\smallskip
\begin{tabularx}{\linewidth}{@{}p{64pt}*{9}{>{\centering\arraybackslash}X}@{}}
\toprule
\multicolumn{10}{@{}l}{\textbf{C. Contact ranking}}\\[2pt]
 & \multicolumn{3}{c}{AUROC (\%) $\uparrow$} & \multicolumn{3}{c}{AP (\%) $\uparrow$} & \multicolumn{3}{c}{AUPRC (\%) $\uparrow$}\\
\cmidrule(lr){2-4} \cmidrule(lr){5-7} \cmidrule(lr){8-10}
Method & ID & OOD & \textcolor{ehiBlue}{\textbf{AoE}} & ID & OOD & \textcolor{ehiBlue}{\textbf{AoE}} & ID & OOD & \textcolor{ehiBlue}{\textbf{AoE}}\\
\midrule
EgoTac & 61.18 & 58.31 & 56.08 & 47.92 & 80.96 & 28.44 & 47.32 & 80.72 & 27.58\\
TouchAnything & 68.33 & 59.80 & \underline{61.64} & 51.98 & 79.61 & \textbf{31.07} & 53.08 & 79.34 & \underline{29.72}\\
TouchAnything v2\textsuperscript{c} & 60.79 & \textendash & \textbf{64.14} & 46.20 & \textendash & 30.86 & 45.00 & \textendash & 29.29\\
TouchAnnotator\textsuperscript{d} & 54.12 & 58.70 & 51.36 & 42.76 & 79.19 & 22.56 & 41.76 & 79.43 & 22.13\\
TactoHand\textsuperscript{b,e} & 54.09 & 59.80 & 55.87 & 40.52 & \underline{82.20} & 27.67 & 39.87 & \underline{82.00} & 26.86\\
\addlinespace[2pt]
FeelFormer-Naive & \underline{85.60} & \textbf{63.08} & 57.08 & \underline{70.81} & 81.80 & \underline{30.93} & \underline{70.11} & 81.59 & \textbf{30.11}\\
\rowcolor{ehiSage!12}
FeelFormer-Full & \textbf{87.13} & \underline{61.65} & 53.00 & \textbf{73.15} & \textbf{82.50} & 28.63 & \textbf{72.42} & \textbf{82.32} & 27.88\\
\end{tabularx}
\par\smallskip
\begin{tabularx}{\linewidth}{@{}p{64pt}*{18}{>{\centering\arraybackslash}X}@{}}
\toprule
\multicolumn{19}{@{}l}{\textbf{D. Relative response}}\\[2pt]
 & \multicolumn{3}{c}{cIoU@0.001 (\%) $\uparrow$} & \multicolumn{3}{c}{Max cIoU (\%) $\uparrow$} & \multicolumn{3}{c}{Reg. cIoU@0.1 (\%) $\uparrow$} & \multicolumn{3}{c}{Resp. vIoU (\%) $\uparrow$} & \multicolumn{3}{c}{MAE $\downarrow$} & \multicolumn{3}{c}{RMSE $\downarrow$}\\
\cmidrule(lr){2-4} \cmidrule(lr){5-7} \cmidrule(lr){8-10} \cmidrule(lr){11-13} \cmidrule(lr){14-16} \cmidrule(lr){17-19}
Method & ID & OOD & \textcolor{ehiBlue}{\textbf{AoE}} & ID & OOD & \textcolor{ehiBlue}{\textbf{AoE}} & ID & OOD & \textcolor{ehiBlue}{\textbf{AoE}} & ID & OOD & \textcolor{ehiBlue}{\textbf{AoE}} & ID & OOD & \textcolor{ehiBlue}{\textbf{AoE}} & ID & OOD & \textcolor{ehiBlue}{\textbf{AoE}}\\
\midrule
EgoTac & 20.84 & 35.54 & 9.29 & 24.55 & 56.10 & 9.44 & \textendash & 0.92 & 0.09 & 13.91 & 22.61 & 7.65 & \textendash & \textendash & \underline{0.0162} & \textendash & \textendash & \underline{0.0560}\\
TouchAnything & 24.69 & 57.15 & 10.25 & \textbf{32.28} & \textbf{80.63} & \underline{12.95} & 16.14 & 9.45 & 2.11 & 15.27 & 20.86 & 6.50 & 0.0212 & 0.0647 & 0.0216 & 0.0553 & 0.1370 & 0.0663\\
TouchAnything v2\textsuperscript{c} & \textbf{29.77} & \textendash & 11.65 & \underline{31.40} & \textendash & 11.76 & 5.82 & \textendash & 4.52 & 11.72 & \textendash & 9.51 & 0.0311 & \textendash & 0.0284 & 0.0635 & \textendash & 0.0681\\
TouchAnnotator\textsuperscript{d} & 15.59 & 38.38 & 7.39 & 16.39 & 39.80 & 7.41 & 6.54 & 10.57 & 2.45 & 10.54 & 22.11 & 9.09 & 0.0279 & \underline{0.0599} & 0.0228 & 0.0697 & 0.1351 & 0.0714\\
TactoHand\textsuperscript{b,e} & 25.72 & 68.67 & \textbf{12.47} & 31.11 & \underline{78.74} & 12.66 & 0.13 & 0.32 & 0.06 & 8.75 & 21.70 & 10.34 & \textendash & \textendash & \textbf{0.0159} & \textendash & \textendash & \textbf{0.0556}\\
\addlinespace[2pt]
FeelFormer-Naive & 28.50 & \underline{68.95} & \underline{11.86} & \textbf{32.28} & \textbf{80.63} & \textbf{13.22} & \underline{23.84} & \underline{16.12} & \underline{4.55} & \underline{22.01} & \underline{24.13} & \underline{11.17} & \underline{0.0200} & 0.0634 & 0.0167 & \underline{0.0489} & \underline{0.1298} & 0.0587\\
\rowcolor{ehiSage!12}
FeelFormer-Full & \underline{29.42} & \textbf{73.19} & 11.43 & \textbf{32.28} & \textbf{80.63} & 12.40 & \textbf{25.57} & \textbf{19.15} & \textbf{5.11} & \textbf{23.58} & \textbf{25.89} & \textbf{12.57} & \textbf{0.0187} & \textbf{0.0584} & 0.0216 & \textbf{0.0474} & \textbf{0.1217} & 0.0595\\
\bottomrule
\end{tabularx}
\par\smallskip\begin{minipage}{\linewidth}\scriptsize\raggedright
OOD uses OakInk2 for geometry and OpenTouch for tactile evaluation. ID averages sources equally. Fixed and max cIoU use positive ground-truth response. Regional cIoU uses a threshold of 0.1 on both maps. EgoTac's archived vIoU uses the original v7 calibration. \textsuperscript{a} Team reference on Touch-AoE GT. \textsuperscript{b} Includes ARCTIC and OakInk2 in training. \textsuperscript{c} Trains on OpenTouch. \textsuperscript{d} Zero outside 127 mapped vertices per hand. \textsuperscript{e} Train-calibrated force.
\end{minipage}
\end{table*}

\begin{table*}[tp]
\centering\footnotesize
\setlength{\tabcolsep}{1.35pt}
\renewcommand{\arraystretch}{1.02}
\caption{FeelFormer variants and cross-appearance results. \textbf{Bold} marks first and \underline{underlining} second.}
\label{tab:app-full-ablation}
\begin{tabularx}{\linewidth}{@{}p{64pt}*{12}{>{\centering\arraybackslash}X}@{}}
\toprule
\multicolumn{13}{@{}l}{\textbf{A. Hand pose and SIF (OakInk2 OOD)}}\\[2pt]
 & \multicolumn{2}{c}{MPJPE (mm) $\downarrow$} & \multicolumn{2}{c}{PA-MPJPE (mm) $\downarrow$} & \multicolumn{2}{c}{MPVPE (mm) $\downarrow$} & \multicolumn{2}{c}{SIF EPE (mm) $\downarrow$} & \multicolumn{2}{c}{Acc@10 (\%) $\uparrow$} & \multicolumn{2}{c}{Acc@50 (\%) $\uparrow$}\\
\cmidrule(lr){2-3} \cmidrule(lr){4-5} \cmidrule(lr){6-7} \cmidrule(lr){8-9} \cmidrule(lr){10-11} \cmidrule(lr){12-13}
Method & ID & OOD & ID & OOD & ID & OOD & ID & OOD & ID & OOD & ID & OOD\\
\midrule
WiLoR & 58.04 & 65.10 & 7.12 & \textbf{6.87} & 58.17 & 64.70 & \textendash & \textendash & \textendash & \textendash & \textendash & \textendash\\
HaWoR & 52.12 & 66.47 & 7.93 & 7.59 & 51.97 & 65.55 & \textendash & \textendash & \textendash & \textendash & \textendash & \textendash\\
SIF-R50 & \textendash & \textendash & \textendash & \textendash & \textendash & \textendash & 26.36 & 61.79 & 32.67 & 14.77 & 88.93 & 64.65\\
\addlinespace[2pt]
FeelFormer-Naive & 31.07 & \textbf{56.32} & \underline{6.80} & 7.74 & 30.94 & \textbf{55.91} & 20.39 & 51.67 & 38.20 & 14.62 & 93.38 & 72.76\\
FeelFormer-Edit & 32.05 & 61.51 & 6.93 & 7.66 & 31.92 & 61.11 & 20.32 & \underline{51.24} & 37.55 & 15.23 & 93.35 & \underline{73.95}\\
FeelFormer-Calb & \textbf{30.25} & \underline{57.95} & 6.85 & 7.52 & \textbf{30.08} & \underline{57.57} & \textbf{19.13} & 51.63 & \underline{39.69} & \underline{15.86} & \textbf{94.30} & 73.87\\
\rowcolor{ehiSage!12}
FeelFormer-Full & \underline{30.59} & 59.41 & \textbf{6.79} & \underline{7.49} & \underline{30.45} & 59.17 & \underline{19.23} & \textbf{50.67} & \textbf{40.43} & \textbf{16.17} & \underline{94.04} & \textbf{74.98}\\
\end{tabularx}
\par\smallskip
\begin{tabularx}{\linewidth}{@{}p{64pt}*{10}{>{\centering\arraybackslash}X}@{}}
\toprule
\multicolumn{11}{@{}l}{\textbf{B. Hand--object proximity (OakInk2 OOD)}}\\[2pt]
 & \multicolumn{2}{c}{ADE (mm) $\downarrow$} & \multicolumn{2}{c}{ADE-100 (mm) $\downarrow$} & \multicolumn{2}{c}{Acc@10 (\%) $\uparrow$} & \multicolumn{2}{c}{Acc@50 (\%) $\uparrow$} & \multicolumn{2}{c}{Accel. (m/s$^2$) $\downarrow$}\\
\cmidrule(lr){2-3} \cmidrule(lr){4-5} \cmidrule(lr){6-7} \cmidrule(lr){8-9} \cmidrule(lr){10-11}
Method & ID & OOD & ID & OOD & ID & OOD & ID & OOD & ID & OOD\\
\midrule
SIF-R50 & 17.42 & 46.97 & 10.37 & 23.09 & 56.10 & 32.01 & 93.51 & 74.65 & 0.920 & 1.036\\
TactoHand\textsuperscript{a} & 16.95 & \textendash & 9.04 & \textendash & 58.18 & \textendash & 92.78 & \textendash & 1.038 & \textendash\\
\addlinespace[2pt]
FeelFormer-Naive & 11.57 & 34.49 & 7.55 & 14.32 & 67.09 & 38.72 & 96.97 & 83.43 & 0.686 & 0.636\\
FeelFormer-Edit & 11.50 & \textbf{33.30} & 7.68 & \textbf{13.57} & 66.11 & \underline{39.74} & 97.05 & \textbf{84.34} & 0.667 & \textbf{0.606}\\
FeelFormer-Calb & \textbf{10.53} & 34.85 & \textbf{7.15} & 14.39 & \textbf{68.77} & 39.51 & \textbf{97.65} & 83.40 & \underline{0.665} & 0.652\\
\rowcolor{ehiSage!12}
FeelFormer-Full & \underline{10.88} & \underline{34.45} & \underline{7.41} & \underline{14.20} & \underline{68.43} & \textbf{41.06} & \underline{97.25} & \underline{83.96} & \textbf{0.638} & \underline{0.610}\\
\end{tabularx}
\par\smallskip
\begin{tabularx}{\linewidth}{@{}p{64pt}*{18}{>{\centering\arraybackslash}X}@{}}
\toprule
\multicolumn{19}{@{}l}{\textbf{C. Tactile contact and response (OpenTouch OOD)}}\\[2pt]
 & \multicolumn{2}{c}{\shortstack{AUROC\\(\%) $\uparrow$}} & \multicolumn{2}{c}{\shortstack{AP\\(\%) $\uparrow$}} & \multicolumn{2}{c}{\shortstack{AUPRC\\(\%) $\uparrow$}} & \multicolumn{2}{c}{\shortstack{cIoU@0.001\\(\%) $\uparrow$}} & \multicolumn{2}{c}{\shortstack{Max cIoU\\(\%) $\uparrow$}} & \multicolumn{2}{c}{\shortstack{Reg. cIoU@0.1\\(\%) $\uparrow$}} & \multicolumn{2}{c}{\shortstack{Resp. vIoU\\(\%) $\uparrow$}} & \multicolumn{2}{c}{\shortstack{MAE\\ $\downarrow$}} & \multicolumn{2}{c}{\shortstack{RMSE\\ $\downarrow$}}\\
\cmidrule(lr){2-3} \cmidrule(lr){4-5} \cmidrule(lr){6-7} \cmidrule(lr){8-9} \cmidrule(lr){10-11} \cmidrule(lr){12-13} \cmidrule(lr){14-15} \cmidrule(lr){16-17} \cmidrule(lr){18-19}
Method & ID & OOD & ID & OOD & ID & OOD & ID & OOD & ID & OOD & ID & OOD & ID & OOD & ID & OOD & ID & OOD\\
\midrule
EgoTac & 61.18 & 58.31 & 47.92 & 80.96 & 47.32 & 80.72 & 20.84 & 35.54 & 24.55 & 56.10 & \textendash & 0.92 & 13.91 & 22.61 & \textendash & \textendash & \textendash & \textendash\\
TouchAnything & 68.33 & 59.80 & 51.98 & 79.61 & 53.08 & 79.34 & 24.69 & 57.15 & \textbf{32.28} & \textbf{80.63} & 16.14 & 9.45 & 15.27 & 20.86 & 0.0212 & 0.0647 & 0.0553 & 0.1370\\
TouchAnything v2\textsuperscript{b} & 60.79 & \textendash & 46.20 & \textendash & 45.00 & \textendash & \textbf{29.77} & \textendash & \underline{31.40} & \textendash & 5.82 & \textendash & 11.72 & \textendash & 0.0311 & \textendash & 0.0635 & \textendash\\
TouchAnnotator\textsuperscript{c} & 54.12 & 58.70 & 42.76 & 79.19 & 41.76 & 79.43 & 15.59 & 38.38 & 16.39 & 39.80 & 6.54 & 10.57 & 10.54 & 22.11 & 0.0279 & 0.0599 & 0.0697 & 0.1351\\
TactoHand\textsuperscript{a,d} & 54.09 & 59.80 & 40.52 & \underline{82.20} & 39.87 & \underline{82.00} & 25.72 & 68.67 & 31.11 & \underline{78.74} & 0.13 & 0.32 & 8.75 & 21.70 & \textendash & \textendash & \textendash & \textendash\\
\addlinespace[2pt]
FeelFormer-Naive & 85.60 & \textbf{63.08} & 70.81 & 81.80 & 70.11 & 81.59 & 28.50 & \underline{68.95} & \textbf{32.28} & \textbf{80.63} & 23.84 & 16.12 & \underline{22.01} & 24.13 & 0.0200 & 0.0634 & 0.0489 & 0.1298\\
FeelFormer-Edit & 85.60 & \underline{62.15} & 70.56 & 81.27 & 69.85 & 81.06 & 28.33 & 67.44 & \textbf{32.28} & \textbf{80.63} & 23.48 & 16.51 & 21.67 & \underline{24.85} & \underline{0.0196} & 0.0598 & \underline{0.0484} & 0.1278\\
FeelFormer-Calb & \underline{86.03} & 61.69 & \underline{71.31} & 82.08 & \underline{70.59} & 81.83 & 28.40 & 57.35 & \textbf{32.28} & \textbf{80.63} & \underline{23.90} & \underline{16.95} & 21.81 & 23.24 & 0.0203 & \textbf{0.0550} & 0.0492 & \underline{0.1240}\\
\rowcolor{ehiSage!12}
FeelFormer-Full & \textbf{87.13} & 61.65 & \textbf{73.15} & \textbf{82.50} & \textbf{72.42} & \textbf{82.32} & \underline{29.42} & \textbf{73.19} & \textbf{32.28} & \textbf{80.63} & \textbf{25.57} & \textbf{19.15} & \textbf{23.58} & \textbf{25.89} & \textbf{0.0187} & \underline{0.0584} & \textbf{0.0474} & \textbf{0.1217}\\
\end{tabularx}
\par\smallskip
\begin{tabularx}{\linewidth}{@{}p{64pt}*{8}{>{\centering\arraybackslash}X}@{}}
\toprule
\multicolumn{9}{@{}l}{\textbf{D. Cross-appearance transfer}}\\[2pt]
\multicolumn{1}{c}{} & \multicolumn{4}{c}{Real gloves (HumanTouch)} & \multicolumn{4}{c}{Edited bare hands (Glove2Hand)}\\
\cmidrule(lr){2-5} \cmidrule(lr){6-9}
Method & \shortstack{Wrist EPE\\(mm) $\downarrow$} & \shortstack{PA-MPJPE\\(mm) $\downarrow$} & \shortstack{Wrist rot.\\($^\circ$) $\downarrow$} & \shortstack{Coverage\\(\%) $\uparrow$} & \shortstack{Reg. cIoU\\(\%) $\uparrow$} & \shortstack{vIoU\\(\%) $\uparrow$} & \shortstack{MAE\\ $\downarrow$} & \shortstack{RMSE\\ $\downarrow$}\\
\midrule
WiLoR & 714.99 & 25.55 & 111.98 & 1.5 & \textendash & \textendash & \textendash & \textendash\\
HaWoR & 563.05 & 26.34 & 93.22 & 4.8 & \textendash & \textendash & \textendash & \textendash\\
SIF-R50 & \textendash & \textendash & \textendash & \textendash & \textendash & \textendash & \textendash & \textendash\\
EgoTac & \textendash & \textendash & \textendash & \textendash & 3.32 & 11.67 & 0.0201 & 0.0530\\
TouchAnything & \textendash & \textendash & \textendash & \textendash & 10.46 & 10.85 & 0.0187 & 0.0548\\
TouchAnything v2\textsuperscript{b} & \textendash & \textendash & \textendash & \textendash & 10.52 & 10.66 & 0.0265 & 0.0741\\
TouchAnnotator\textsuperscript{c} & \textendash & \textendash & \textendash & \textendash & 11.27 & 12.32 & 0.0381 & 0.0778\\
TactoHand\textsuperscript{a,d} & \textendash & \textendash & \textendash & \textendash & 1.07 & 10.21 & 0.0178 & 0.0561\\
\addlinespace[2pt]
FeelFormer-Naive & \textbf{74.19} & 20.93 & 48.54 & \textbf{100.0} & 16.16 & 16.14 & 0.0313 & 0.0651\\
FeelFormer-Edit & \underline{79.18} & \textbf{17.50} & 43.45 & \textbf{100.0} & 22.82 & \underline{20.05} & \underline{0.0221} & 0.0538\\
FeelFormer-Calb & 81.27 & \underline{18.49} & \underline{39.43} & \textbf{100.0} & \underline{23.68} & 19.91 & 0.0224 & \underline{0.0535}\\
\rowcolor{ehiSage!12}
FeelFormer-Full & 89.10 & 18.91 & \textbf{37.64} & \textbf{100.0} & \textbf{25.20} & \textbf{21.72} & \textbf{0.0212} & \textbf{0.0527}\\
\bottomrule
\end{tabularx}
\par\smallskip\begin{minipage}{\linewidth}\scriptsize\raggedright
FeelFormer-Calb extends FeelFormer-Edit with intrinsics sampling, mirroring, and geometric equivariance. ID averages v7 test sources equally. Cross-appearance ranks compare the matched recipes. WiLoR and HaWoR pose errors use detected hands. EgoTac's archived vIoU uses the original v7 calibration. \textsuperscript{a} Includes ARCTIC and OakInk2 in training. \textsuperscript{b} Trains on OpenTouch. \textsuperscript{c} Zero outside 127 mapped vertices per hand on ID/OOD. Cross-appearance uses the earlier mapping. \textsuperscript{d} Train-calibrated force.
\end{minipage}
\end{table*}

\begin{table}[tbp]
\centering\footnotesize
\caption{TactoHand auxiliary metrics from the original evaluation.}
\label{tab:app-tactohand}
\setlength{\tabcolsep}{3pt}
\begin{tabularx}{\linewidth}{@{}Xrrr@{}}
\toprule Metric & ID & OOD & AoE \\ \midrule
G contact AUROC (\%) & 92.97 & 98.20 & 91.02\\
G contact AP (\%) & 71.15 & 87.62 & 50.89\\
T vertex Contact IoU (\%) & 6.88 & 12.71 & 6.82\\
T contact AUPRC (\%) & 39.87 & 82.00 & 55.76\\
Force--response AUROC (\%) & 61.37 & 79.85 & 71.99\\
Force--response AP (\%) & 12.43 & 42.57 & 7.10\\
\bottomrule\end{tabularx}
\par\smallskip\begin{minipage}{\linewidth}\scriptsize\raggedright
Force--response ranking uses force magnitude and a measured response threshold of 0.1.
\end{minipage}
\end{table}

\textbf{Baseline outputs.} TactoHand is evaluated with the official Temporal checkpoint at 10\,Hz with 32-frame windows. ID/OOD use the Touch-AoE splits. The evaluated ARCTIC recordings are marked as training data in TactoHand's release. Table~\ref{tab:specialists} reports its scalar proximity, and Table~\ref{tab:app-tactohand} reports auxiliary metrics. SIF EPE and SIF accuracy require directed 3D vectors. TactoHand response is \(\mathrm{clip}(0.180955\,\max(0,f_z),0,1)\), where \(f_z\) is the gated local normal component and the scale is fitted on 96 training recordings. TouchAnnotator uses its directly mapped MANO predictions and sets other vertices to zero. Pose scores use each method's supported predictions.
\begin{table}[tbp]
  \centering
  \caption{Matched controls for regional contrast.}
  \label{tab:app-cross-controls}
  \small
  \setlength{\tabcolsep}{3pt}
  \begin{tabular}{@{}lrrr@{}}
    \toprule
    Variant & \shortstack{Gloved wrist\\(mm) \(\downarrow\)} & \shortstack{Gloved\\PA-MPJPE\\(mm) \(\downarrow\)} & \shortstack{Bare cIoU\\(\%) \(\uparrow\)} \\
    \midrule
    Calibrated augmentation & 89.55 & 17.67 & 23.75 \\
    Dual-view only & 94.82 & 18.11 & 24.38 \\
    Dual-view + SupCon & 80.38 & 18.32 & 25.35 \\
    \bottomrule
  \end{tabular}
\end{table}

\subsection{Cross-appearance evaluation and matched controls}

The real-glove HumanTouch test takes 100 frames from each of 100 held-out parent groups. It uses calibrated native hand kinematics as the geometry reference. The edited bare-hand test uses 10,000 frames from 141 Glove2Hand parent clips, including 8,682 frames from TouchScale. The response reference is taken from the paired original glove recording. It is scored on the valid tactile support of the corresponding source frame.
Both dual-view rows share the same supervision. The second adds supervised regional contrast.

\section{Paired video editing}
\label{app:editing}
\begin{figure*}[tp]
  \centering
  \includegraphics[scale=0.25]{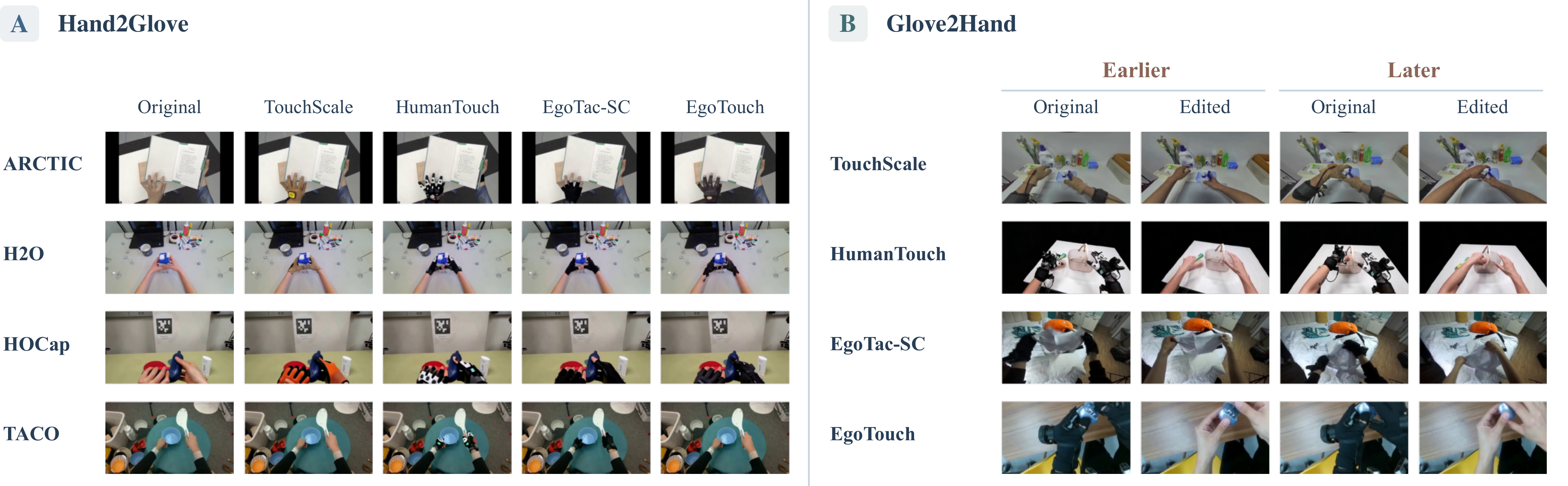}
  \caption{Matched appearance edits. (A) Four reference glove appearances for each original geometry frame. (B) Source and edited views at two times in each tactile interaction.}
  \label{fig:app-edit-pairs}
\end{figure*}

\begin{figure*}[tp]
  \centering
  \includegraphics[scale=0.25]{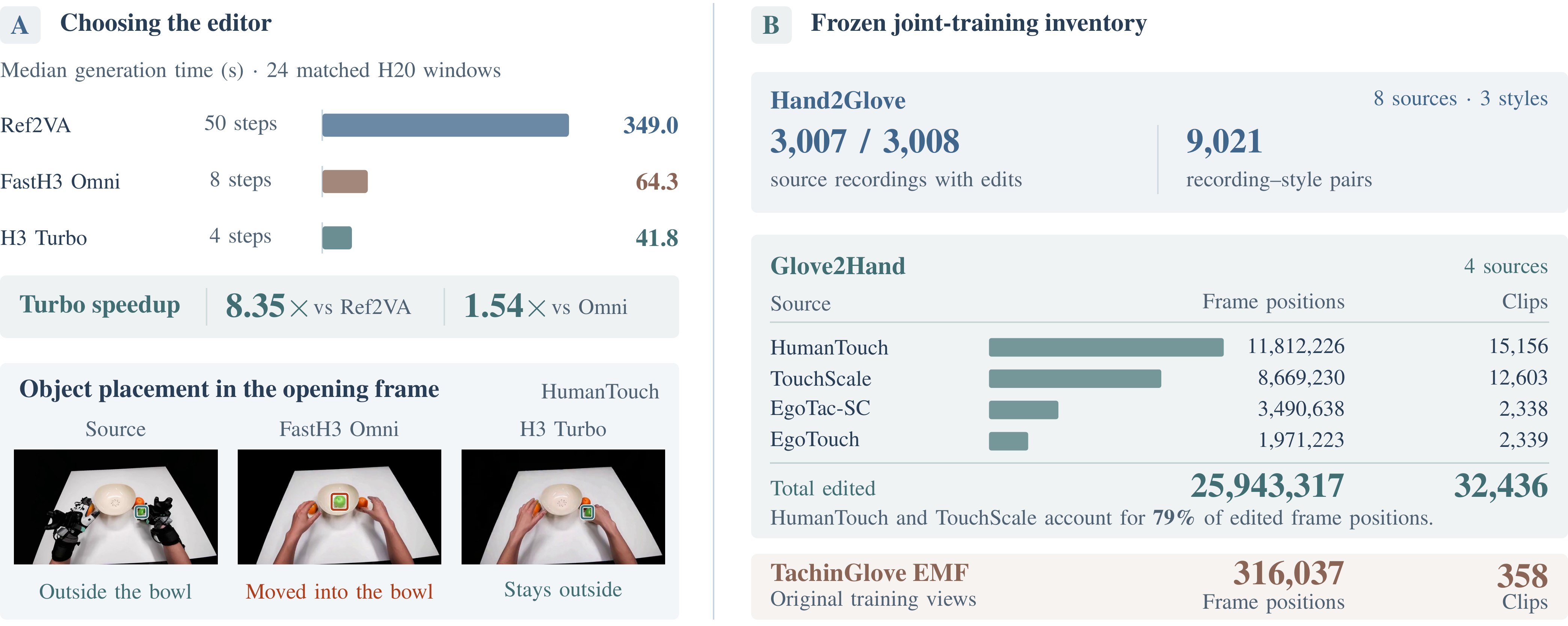}\space\space
  \caption{Editor selection and training inventory. (A) H20 generation timings and a same-frame example of object drift. (B) Edited media and original TachinGlove EMF views in the joint training manifest.}
  \label{fig:app-edit-inventory}
\end{figure*}

\subsection{Edit design and training inventory}

\textbf{Two complementary edits.}
Hand2Glove starts from a bare-hand interaction with measured geometry. A projected or detected hand seeds segmentation, and the edit mask extends to the wrist to accommodate glove material and hardware. A real glove image sets the appearance. We fix one reference per recording and style before windowing so neighboring windows and retries follow the same appearance. The geometry labels and their support come from the original recording.

Glove2Hand starts from video with synchronized sensor observations. H3 sees the original glove video and a prompt that asks it to preserve the camera viewpoint, object identity, finger articulation, and the timing of grasps and releases. Each edited view uses the source interaction's tactile measurements and observation mask. Figure~\ref{fig:app-edit-pairs} shows same-event results for both directions.

\textbf{Editor choice.}
We compared native Ref2VA (50 steps), FastH3 Omni (8 steps), and H3 Turbo (4 steps) on 24 matched windows covering HumanTouch, TouchScale, and EgoTac-SC. We used the same source excerpts, prompt, seed, and BF16 precision. The H20 timings include video encoding, denoising, and video decoding. Median time per window was 349.0, 64.3, and 41.8\,s, respectively (Fig.~\ref{fig:app-edit-inventory}A). Turbo is the production setting because it gave the highest throughput in this comparison and supports the video and mask controls used here. We screened visual fidelity separately. For example, Omni moves a green object into the bowl in the opening frame, while the same Turbo frame keeps it outside.

\textbf{Production and training coverage.}
The four-style Hand2Glove catalog contains 33,784 variants from 8,446 recordings (19.47M frame positions). The frozen training manifest uses three styles across eight geometry sources. As shown in Fig.~\ref{fig:app-edit-inventory}B, the 32,436 edited tactile clips cover 25,943,317 frame positions across four sources. TachinGlove EMF contributes 358 original clips with 316,037 frame positions.

\begin{figure*}[tp]
\centering
\includegraphics[scale=0.25]{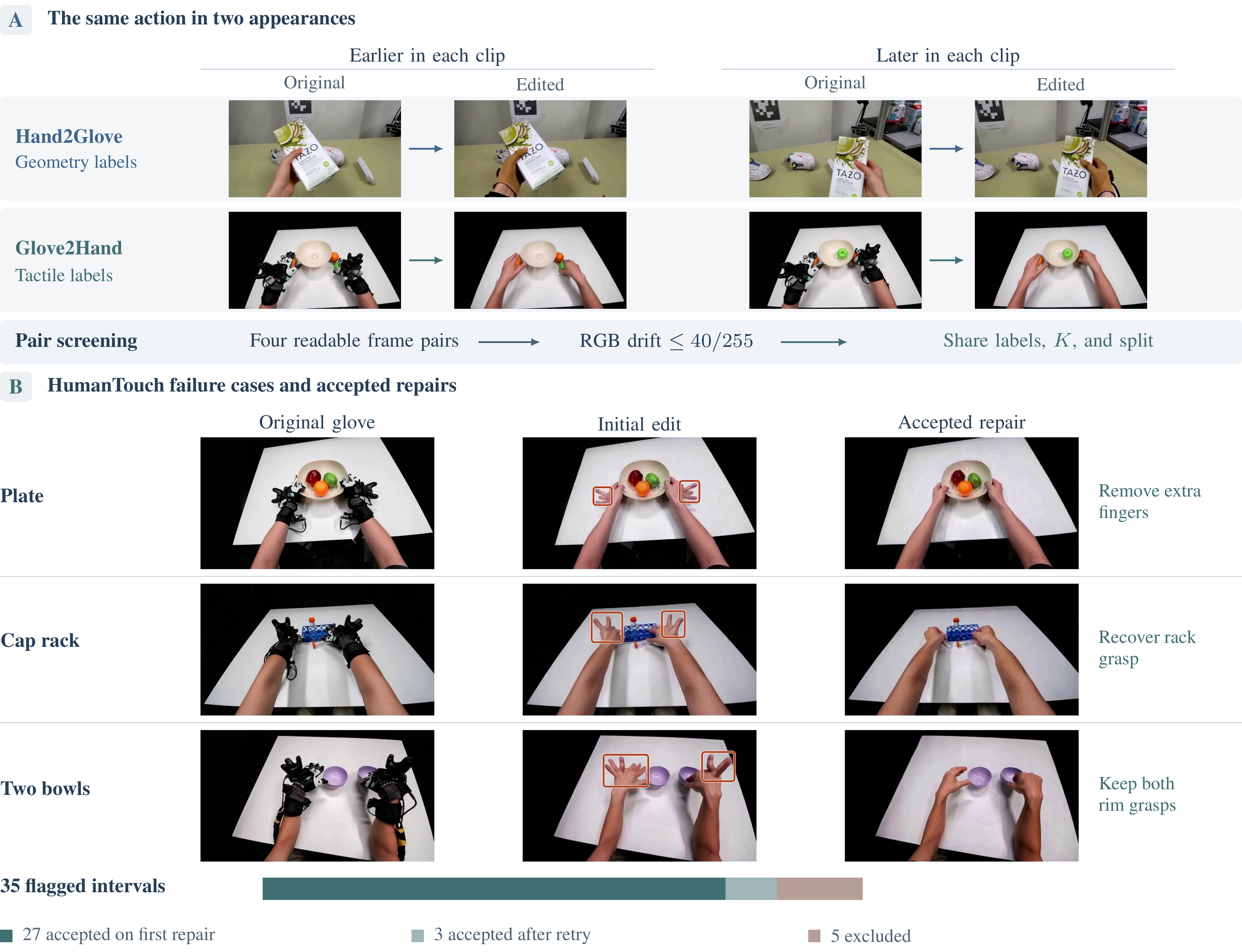}\space\space
\caption{Pair assembly and targeted repair. (A) Two moments per recording show which action is retained. Accepted edits inherit the geometry labels for Hand2Glove and the tactile labels for Glove2Hand. (B) All three columns share the same frame within each case. Boxes identify the malformed fingers and grasps in the initial edits. The counts refer to 35 previously flagged HumanTouch intervals.}
\label{fig:app-edit-repair}
\end{figure*}

\subsection{Frame alignment and repair}

\textbf{Restoring the source timeline.}
The editor processes overlapping windows at a 24\,Hz time base. We retain the corresponding source frames and assemble the final \(512\times288\) tactile video at 30\,Hz. Same-frame optical flow blends competing edits across window seams. We check decoded frame counts and display timestamps and retain the original sensor arrays and metadata. Each output frame inherits its source index.

\textbf{Admitting a pair.}
We require four readable matched frames and screen the mean absolute RGB difference at \(40/255\). The pair shares one spatial augmentation with independently sampled color transforms. The global screen checks gross deviations. We inspect source and edited frames side by side to check finger shape, object identity, grasp location, and timing (Fig.~\ref{fig:app-edit-repair}A).

\textbf{Repairing hardware artifacts.}
In HumanTouch, parts mounted on the glove can become extra fingers. Our two-pass repair first removes the protruding hardware while retaining the glove, then removes the glove using the intermediate video as the reference. Each pass uses four denoising steps. Reviewers compare both hand and object positions at the same source frames before replacing a flagged interval. Adjacent frames remain on the same timeline.

\textbf{Quality checks on selected windows.}
In a targeted 12-window audit, both hand shape and interaction passed for 4 direct edits and 8 two-pass edits. A second-seed check on four windows passed two in both routes. A separate audit accepted 30 of 35 previously flagged intervals after repair. Figure~\ref{fig:app-edit-repair}B illustrates accepted cases. The counts summarize these targeted reviews.

\begin{figure*}[!t]
  \centering
  \includegraphics[scale=0.25]{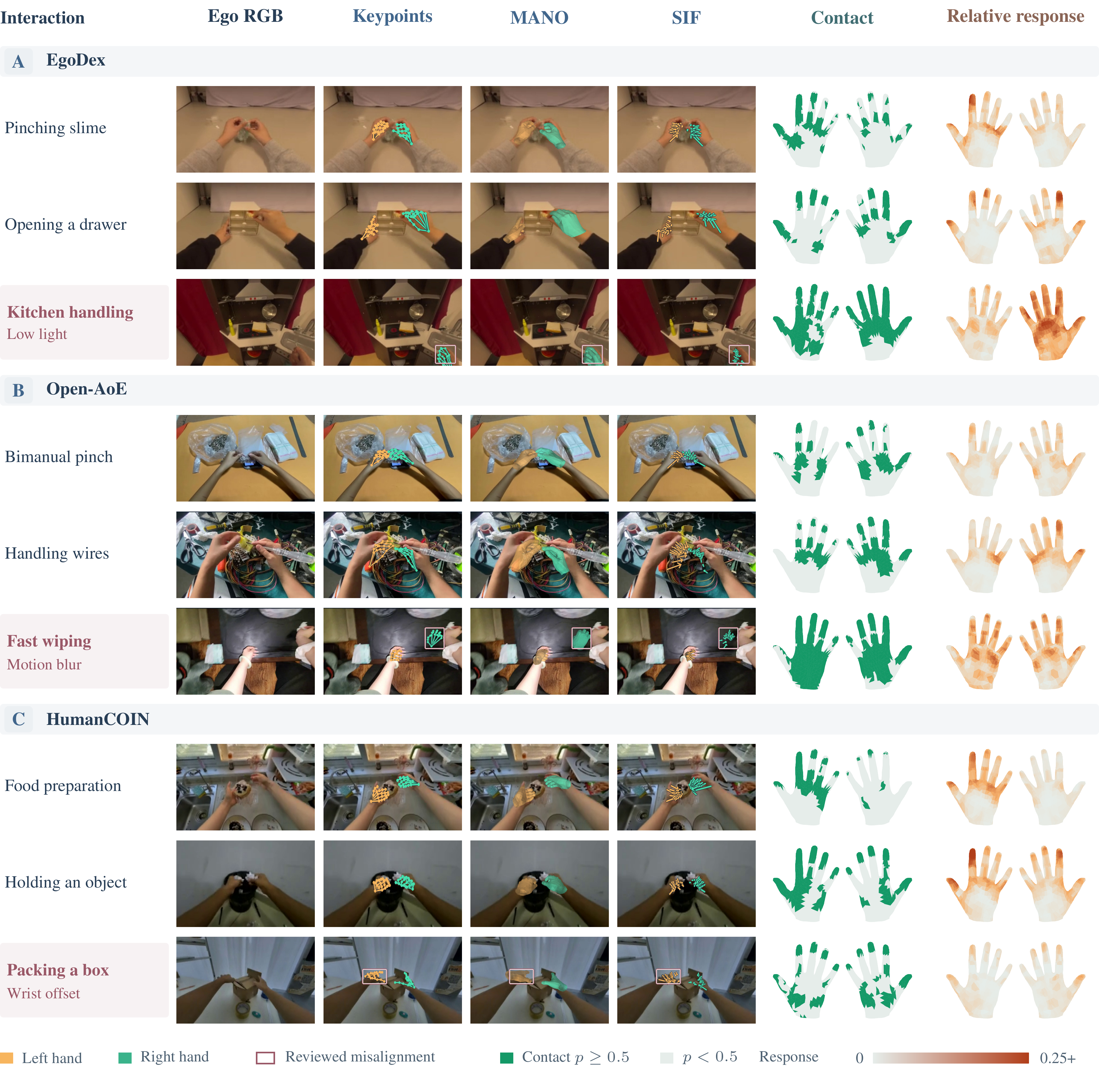}\space\space
  \caption{\textbf{FeelFormer predictions on open video.} Each row shows the final input frame, projected hand keypoints, MANO, SIF, and bilateral palmar maps. Each source includes two selected predictions and one reviewed failure.}
  \label{fig:app-wild}
\end{figure*}

\section{Additional qualitative observations}
\label{app:qualitative}

Figure~\ref{fig:app-wild} follows the four FeelFormer outputs on the same frame across nine clips from EgoDex, Open-AoE, and HumanCOIN. Projected keypoints show joint articulation, and MANO shows the surrounding hand surface. SIF points from hand anchors toward the predicted object surface. The last two columns show contact probability thresholded at 0.5 and continuous relative response on both palms. The palm maps share a display scale across all rows.

\textbf{Interaction cues across tasks.}
In EgoDex, the skeletons follow the pinching fingers and the two grips used to open the drawer. In Open-AoE, SIF points toward the handled objects during a bimanual pinch and while holding wires against a cluttered background. In HumanCOIN food preparation, predicted response is stronger on one palm, while holding an object produces response on both. The pose and SIF localize the interaction in the image, while the palmar maps show how the model distributes response over the hand.

\textbf{Failure modes.}
In the dark kitchen frame, the hand is partly visible at the lower edge and its estimated pose is uncertain. In the fast wipe, the projected fingers are displaced from the moving hand. In the packing clip, one wrist and its corresponding SIF are misaligned with the visible hand. The contact and response maps can still appear structured in these cases. Comparing RGB, keypoints, and SIF makes such geometry errors visible before interpreting the palm maps.

\subsection{Interpreting the four predictions together}

\textbf{Image coordinates and the hand surface.}
Keypoints, mesh, and SIF are projected into the camera image, so a wrist displacement is visible as a mismatch with the RGB. Contact and response are displayed on a canonical palm. A coherent palm pattern can therefore accompany a misplaced mesh, as the packing example illustrates. In that case the pattern remains interpretable on the hand surface, while its proposed location on the object is unreliable. Comparing both views helps identify which part of the prediction needs scrutiny.

\textbf{Contact and response.}
The contact map highlights vertices whose predicted contact probability is at least 0.5. The response map shows the separate continuous estimate on the same vertices. This distinction matters for a pinch, where several fingertips can be in contact while the model assigns larger response to a smaller area. The common display range in Fig.~\ref{fig:app-wild} makes those spatial patterns easier to compare. Its values express relative response and do not give force in physical units.

\textbf{Scope of the examples.}
Each image shows the last frame of the predictor's four-frame input. The gallery illustrates spatial alignment, and contact onset or release can only be checked by following neighboring frames. The selected examples illustrate both plausible predictions and recognizable errors. Sensor-based accuracy is measured on the instrumented tactile tracks in Table~\ref{tab:specialists}. The robot experiments in Sec.~\ref{sec:transfer} test whether the FeelFormer Annotations are useful for pretraining.

\end{document}